\documentclass{article}

\usepackage{microtype}
\usepackage{graphicx}
\usepackage{booktabs}
\usepackage[utf8]{inputenc} 
\usepackage[T1]{fontenc}    
\usepackage{url}            
\usepackage{amsfonts}       
\usepackage{nicefrac}       
\usepackage{xcolor}         

\usepackage{hyperref}
\usepackage{xurl} 

\usepackage[preprint]{icml2027}

\usepackage{amsmath,amsfonts,bm}

\def\eqref#1{equation~\ref{#1}}

\def\1{\bm{1}}

\DeclareMathAlphabet{\mathsfit}{\encodingdefault}{\sfdefault}{m}{sl}
\SetMathAlphabet{\mathsfit}{bold}{\encodingdefault}{\sfdefault}{bx}{n}

\DeclareMathOperator*{\argmin}{arg\,min}

\newif\ifshowrevisions
\showrevisionsfalse
\definecolor{revisionred}{RGB}{190,30,45}
\newcommand{\revised}[1]{\ifshowrevisions\textcolor{revisionred}{#1}\else#1\fi}
\newenvironment{revisedblock}{\begingroup\ifshowrevisions\color{revisionred}\fi}{\endgroup}

\usepackage{amsmath}
\usepackage{threeparttable}
\usepackage{multirow}
\usepackage{makecell}
\usepackage{enumitem}
\usepackage{tikz}
\usepackage{amsthm}
\newtheorem{proposition}{Proposition}
\usetikzlibrary{arrows.meta,calc,positioning,shapes.geometric}

\newsavebox{\ctbox}\newlength{\ctwidth}\newlength{\ctgap}
\newcommand{\compacttabular}[3]{%
  \begingroup\setlength{\tabcolsep}{0pt}\settowidth{\ctgap}{00}%
  \sbox{\ctbox}{\begin{tabular}{@{}#2@{}}#3\end{tabular}}%
  \setlength{\ctwidth}{\wd\ctbox}\addtolength{\ctwidth}{#1\ctgap}\addtolength{\ctwidth}{-\ctgap}%
  \ifdim\ctwidth>\linewidth\setlength{\ctwidth}{\linewidth}\fi
  \begin{tabular*}{\ctwidth}{@{\extracolsep{\fill}}#2@{}}#3\end{tabular*}%
  \endgroup}

\icmltitlerunning{InertialBridge}

\begin{document}

\twocolumn[
  \icmltitle{One-Step Paired Transport Is Regression: Bridge Matching and Boundary Supervision in Dense Inertial Odometry}

  \begin{icmlauthorlist}
    \icmlauthor{I-Hao Lu}{kaist}
    \icmlauthor{Dongsoo Han}{kaist}
  \end{icmlauthorlist}
  \icmlaffiliation{kaist}{School of Computing, Korea Advanced Institute of Science and Technology (KAIST), Daejeon, South Korea}
  \icmlcorrespondingauthor{I-Hao Lu}{jacklu333333@kaist.ac.kr}
  \icmlcorrespondingauthor{Dongsoo Han}{ddsshhan@kaist.ac.kr}
  \icmlkeywords{Inertial odometry, bridge matching, conditional generation, state-space models}

  \vskip 0.3in
]

\printAffiliationsAndNotice{}

\begin{abstract}
\begin{revisedblock}
  State-of-the-art learned inertial odometry has largely converged on window-level displacement regression in the benchmarks we evaluate: EqNIO returns one displacement per one-second IMU window, i.e.\ one estimate per second at $100$\,Hz, and estimators that keep the input rate are less accurate or sample iteratively. For deterministic paired bridges, source-conditioned matching is regression in disguise: the deployed one-step map is fixed by the boundary drift, and standard uniform timestep sampling never draws it. We establish this collapse analytically -- interior bridge targets are algebraically identified and one Euler step is exact at the optimum -- and the empirical evidence is consistent with it: under a matched control the paired tests do not detect an improvement in converged trajectory accuracy from the interior bridge term, and we claim no equivalence; the ten-epoch matched sweep’s uniform-scheduling failure is attributed to convergence-rate under stacking (the converged $\rho=0\times$stacking cell is unrun). The testbed, \textbf{InertialBridge} (IB), predicts $100$ samples of 3D velocity per one-second IMU window in a single network evaluation; on RoNIN its paired tests do not detect an ATE difference from the window-level state of the art, and we do not claim equivalence. Its gain is output resolution: $100$ estimates per evaluation versus $1$, about $8.7$ versus $840$\,MFLOPs per estimate at equal cost per second of data ($0.87$ vs.\ $0.84$\,GFLOPs), non-causal within a window. The structured kinematic loss and the backbone, not the interior bridge term, carry the accuracy effects we report; the residual dense-output gain is uncontrolled against reference differentiation noise.
\end{revisedblock}
\end{abstract}
\section{Introduction}

Inertial Measurement Units (IMUs) are foundational to navigation, robotics, and control, providing continuous high-frequency linear acceleration $\tilde{\vec{a}}$ and angular rate $\tilde{\vec{\omega}}$. However, ubiquitous Micro-Electro-Mechanical Systems (MEMS) IMUs suffer from severe noise and bias instability, which degrades kinematic estimation and makes reliable low-cost tracking difficult.

Conventional motion estimation relies on kinematic models coupled with Extended Kalman Filters (EKFs)~\citep{li2023adaptive}. Learned estimators such as IONet~\citep{Chen_Lu_Markham_Trigoni_2018}, RoNIN~\citep{herath2020ronin}, the network of TLIO~\citep{liu2020tlio}, and the equivariant EqNIO~\citep{jayanth2025eqnio} have advanced inertial odometry, but they regress a single velocity or displacement per window, so with the 100-sample windows at 100\,Hz used in our protocol they return one estimate per second and within-window motion is not resolved at the output.

Dense estimators predict kinematics at every input sample. The primary problem we address is temporal output resolution: accuracy and per-window cost are constraints the estimator must meet, not the improvement we claim. In our RoNIN evaluation (\autoref{tab:baseline_position_error}), the strongest baselines span an accuracy--resolution trade-off, with the dense recurrent models between them. EqNIO, the strongest learned inertial-odometry baseline in our evaluation, makes displacement regression robust to device heading through a canonical frame and subequivariance~\citep{jayanth2025eqnio}; it is the most accurate baseline in our evaluation but returns one displacement per window, with $4.7\times$ the FLOPs of the equally sized TLIO network. DiffusionIMU denoises the inertial signal into a dense velocity sequence~\citep{teng2025diffusionimu}; it keeps the input resolution but costs over $200\times$ the FLOPs of EqNIO across its $100$ steps, has the highest latency of all models, and is still less accurate, so moving from DiffusionIMU to EqNIO trades temporal resolution for accuracy. Flow Matching (FM) and Bridge Matching (BM) learn vector fields along straight paths~\citep{lipman2023flow,shi2023diffusion} and can produce dense outputs in few steps, but on paired data a drift that sees only the current state must average crossing displacements and can rewire pairs~\citep{liu2023rectified,de2023augmented}.

We propose InertialBridge (IB), a VAE-based Conditional BM (CBM) framework for dense reconstruction of observed IMU windows. After receiving a complete one-second window, IB predicts velocity $\vec{v}$ and angular-rate $\vec{\omega}$ at all $100$ input samples in one network evaluation. Source conditioning makes every interior bridge target algebraically identifiable, separating interior reconstruction from prediction at the source boundary $t=0$. The boundary-weighted scheduler $\pi_\rho$ directly supervises this deployed query. Our population analysis establishes exact integration of the optimal field by one Euler step and identifies the boundary drift as the determinant of the prediction, which at the optimum is the regression of the target on the window. \revised{In a matched ten-epoch sweep over three seeds, with source stacking active in every row, uniform scheduling gives $1.9$--$2.6$ times the ATE of schedules with a boundary atom; per window IB is not cheaper than EqNIO ($0.87$ vs.\ $0.84$\,GFLOPs), and its gain is $100$ dense estimates per evaluation. IB is non-causal within a window, so its advantage applies to dense reconstruction of an observed window.}

The primary contributions of this work are as follows:
\begin{itemize}[noitemsep, topsep=0pt]
  \item A source-augmented bridge-matching objective with a boundary-weighted time scheduler $\pi_\rho$, and its population analysis for paired sensor-to-kinematics estimation: the source identifies every interior target, the optimum is exact under one Euler step (indeed any consistent explicit Runge--Kutta scheme), and the deployed prediction is set by the boundary drift alone, which the uniform scheduler of BM leaves unsupervised (Propositions~\ref{prop:drift}--\ref{prop:consistency}). \revised{Thus the deployed one-step predictor is the regression of the target on the window, which interior samples leave unchanged at the population optimum.}
  \item InertialBridge, which parameterizes the drift with a Mamba3 state-space network, conditions it on a frozen-VAE latent, and trains it with a structured velocity and angular-rate loss.
  \item \revised{A negative result: under a matched control the paired tests do not detect an improvement in converged trajectory accuracy from the interior bridge term ($p_{\mathrm{W}}=0.64/0.83$; no equivalence is claimed); the boundary atom’s measurable effect is consistent with a convergence-rate effect (the converged $\rho=0\times$stacking cell is unrun), and the only consistent gain of interior samples is a small dense-output improvement that is uncontrolled against reference differentiation noise.}
  \item \revised{An evaluation on RIDI, RoNIN, OxIOD, and TLIO separating window-level from dense estimators, with per-window cost, paired tests, three seeds, component ablations, per-sample errors, and a matched scheduler sweep with a boundary-matched control (\autoref{tab:baseline_position_error}, \autoref{tab:ablation}, \autoref{tab:per_sample}).}
\end{itemize}

\section{Related Work}

\subsection{Model-Based and Learned Inertial Odometry}
Classical inertial tracking combines strapdown integration with EKF/UKF updates and domain-specific constraints such as ZUPT~\citep{foxlin2005pedestrian,wang2015stance,li2023adaptive}. Learned estimators instead regress motion from IMU windows, including IONet~\citep{Chen_Lu_Markham_Trigoni_2018}, RIDI~\citep{yan2018ridi}, and RoNIN~\citep{herath2020ronin}. Hybrid systems such as TLIO~\citep{liu2020tlio} place learned displacement and uncertainty estimates inside a filter that propagates the raw IMU at its native rate, and AirIMU learns dense corrections and uncertainties of the IMU signal itself~\citep{qiu2023airimu}.

\subsection{Generalization, Representations, and Efficient Backbones}
Recent work addresses robustness by changing the representation or training distribution. AirIO combines learned inertial features with attitude-aware filtering for UAV odometry~\citep{qiu2025airio}, and explicit continuous bias dynamics offer a complementary correction strategy~\citep{liu2025debiasing}. EqNIO uses canonical displacement priors and subequivariance to improve geometric generalization~\citep{jayanth2025eqnio}, and Neural Inertial Odometry from Lie Events encodes event streams through SE(3)-aware preintegration~\citep{jayanth2025lieevents}. Tartan IMU scales inertial pretraining across platforms and uses lightweight adaptation~\citep{zhao2025tartan}. InertialBridge is complementary: it keeps the windowed IMU input and changes the training objective and output resolution.

\subsection{Transport Models for Paired Signals}
DiffusionIMU adapts diffusion-style conditional denoising to inertial signals and predicts dense velocity~\citep{teng2025diffusionimu}. Flow Matching and Bridge Matching learn continuous-time transport between distributions~\citep{lipman2023flow,shi2023diffusion}, and rectified flow straightens such paths to enable few-step sampling~\citep{liu2023rectified}. For paired data, I2SB and denoising diffusion bridge models transport a source to its target along stochastic bridges~\citep{liu2023i2sb,zhou2024ddbm}, InDI restores images by regressing along the straight interpolation between degraded and clean pairs~\citep{delbracio2023inversion}, and stochastic interpolants admit data-dependent couplings~\citep{albergo2024stochastic}. Augmented bridge matching shows that a drift conditioned on the initial point preserves the training coupling~\citep{de2023augmented}. One-step generation is otherwise obtained by consistency training~\citep{song2023consistency} or by distilling a trained bridge~\citep{gushchininverse}. Source conditioning~\citep{de2023augmented} and regression along straight paired interpolations~\citep{delbracio2023inversion} are therefore not new in themselves; in the deterministic limit transport collapses to regression of the target on the source, and IB adds an explicit atom at the source boundary. Its contribution is an exact characterization of that collapse: every interior target becomes identifiable, one Euler step is exact at the optimum without distillation, and $\rho$ controls supervision at the deployed boundary.

\section{Methodology}
\label{sec:methodology}

\begin{figure}[t]
  \centering
  \resizebox{0.70\linewidth}{!}{\input{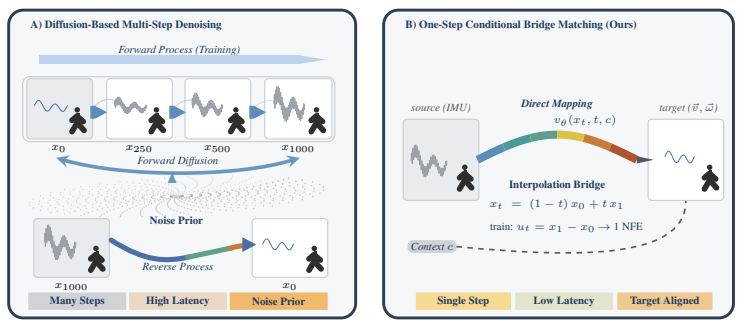}}
  \caption{\textbf{Conceptual comparison.} (A) Diffusion models denoise a noise prior over many steps. (B) InertialBridge learns the drift $v_\theta$ of the bridge $x_t=(1-t)x_0+t x_1$ from the paired IMU window $x_0$ to the kinematic target $x_1$, with $c=(x_0,z_c)$; inference takes one Euler step from $t=0$.}
  \label{fig:difference}
\end{figure}
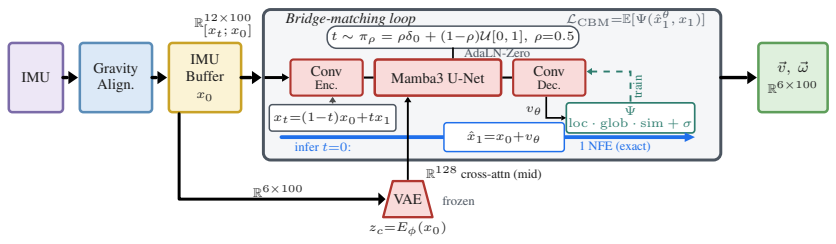
\begin{figure}[!ht]
  \centering
  \resizebox{0.75\linewidth}{!}{


\definecolor{ink}{HTML}{1E1E1E}
\definecolor{box1}{HTML}{EDE7F6}
\definecolor{box1b}{HTML}{7B6BA8}
\definecolor{box2}{HTML}{DCE9F7}
\definecolor{box2b}{HTML}{5B8DB8}
\definecolor{box3}{HTML}{FBF3D5}
\definecolor{box3b}{HTML}{C9A227}
\definecolor{contf}{HTML}{F5F6F8}
\definecolor{contb}{HTML}{4C5560}
\definecolor{pinkf}{HTML}{F9DBDA}
\definecolor{pinkb}{HTML}{B0362F}
\definecolor{box4}{HTML}{DFF0DD}
\definecolor{box4b}{HTML}{5E9E5A}
\definecolor{loopc}{HTML}{2E7D6F}
\definecolor{inferc}{HTML}{1F6FEB}

\newcommand{\brarow}[3]{%
  \draw[line width=1.6pt, black, line cap=round] (#1,#3) -- (#2-0.18,#3);
  \fill[black] (#2-0.16,#3-0.11) -- (#2-0.16,#3+0.11) -- (#2,#3) -- cycle;
}
\newcommand{\buarrow}[3]{%
  \draw[line width=1.6pt, black, line cap=round] (#1,#2) -- (#1,#3-0.18);
  \fill[black] (#1-0.11,#3-0.16) -- (#1+0.11,#3-0.16) -- (#1,#3) -- cycle;
}

\begin{tikzpicture}
\path[use as bounding box] (0,0) rectangle (13.97,4.05);
\pgfmathsetmacro{\cy}{2.65}

\node[draw=box1b, fill=box1, line width=1.2, rounded corners=0.06cm,
      minimum width=0.90cm, minimum height=1.15cm,
      align=center, font=\scriptsize, text=ink] (imu) at (0.52,\cy) {IMU};
\node[draw=box2b, fill=box2, line width=1.2, rounded corners=0.06cm,
      minimum width=1.20cm, minimum height=1.15cm,
      align=center, font=\scriptsize, text=ink] (grav) at (1.85,\cy) {Gravity\\Align.};
\node[draw=box3b, fill=box3, line width=1.2, rounded corners=0.06cm,
      minimum width=1.20cm, minimum height=1.15cm,
      align=center, font=\scriptsize, text=ink] (buf) at (3.33,\cy) {IMU\\Buffer\\{\tiny $x_0$}};
\brarow{0.97}{1.22}{\cy}
\brarow{2.45}{2.70}{\cy}
\brarow{3.93}{4.27}{\cy}
\node[font=\tiny, text=ink, anchor=east] at (4.24,3.42) {$[x_t;x_0]$};
\node[font=\tiny, text=ink, anchor=east] at (4.24,3.60) {$\mathbb{R}^{12\times100}$};

\fill[contf, draw=contb, line width=1.4, rounded corners=0.12cm]
  (4.30,1.28) rectangle (11.90,3.78);
\node[font=\scriptsize\itshape, text=ink, anchor=west] at (4.55,3.62) {Bridge-matching loop};
\node[font=\tiny, text=contb, anchor=east] at (11.78,3.62) {$\mathcal{L}_{\rm CBM}{=}\mathbb{E}[\Psi(\hat{x}_1^\theta,x_1)]$};
\node[draw=contb, fill=white, line width=0.7, rounded corners=0.16cm,
      inner sep=2pt, minimum width=2.60cm, minimum height=0.30cm, align=center,
      font=\tiny, text=ink] (tpill) at (7.45,3.32) {$t\sim\pi_\rho=\rho\delta_0+(1{\rm -}\rho)\mathcal{U}[0,1],\ \rho{=}0.5$};

\node[draw=pinkb, fill=pinkf, line width=1.0, rounded corners=0.05cm,
      inner sep=2pt, minimum width=1.20cm, minimum height=0.60cm, align=center,
      font=\scriptsize, text=ink] (enc) at (5.35,2.65) {Conv\\[-2pt]{\tiny Enc.}};
\node[draw=pinkb, fill=pinkf, line width=1.2, rounded corners=0.05cm,
      inner sep=2pt, minimum width=2.10cm, minimum height=0.60cm, align=center,
      font=\scriptsize, text=ink] (mam) at (7.20,2.65) {Mamba3 U-Net};
\node[draw=pinkb, fill=pinkf, line width=1.0, rounded corners=0.05cm,
      inner sep=2pt, minimum width=1.20cm, minimum height=0.60cm, align=center,
      font=\scriptsize, text=ink] (dec) at (9.05,2.65) {Conv\\[-2pt]{\tiny Dec.}};
\draw[line width=0.8pt, black] (7.45,3.15) -- (7.45,2.97);
\node[font=\tiny, text=contb, anchor=west] at (7.51,3.06) {AdaLN-Zero};
\draw[line width=1.0pt, black] (5.97,2.65) -- (6.13,2.65);
\draw[line width=1.0pt, black] (8.27,2.65) -- (8.43,2.65);
\draw[line width=1.4pt, black] (4.32,2.65) -- (4.61,2.65);
\fill[black] (4.61,2.58) -- (4.61,2.72) -- (4.73,2.65) -- cycle;

\node[draw=contb, fill=white, line width=0.7, rounded corners=0.05cm,
      inner sep=2pt, minimum width=2.10cm, minimum height=0.44cm, align=center,
      font=\tiny, text=ink] (xt) at (5.45,1.98) {$x_t{=}(1{-}t)x_0{+}tx_1$};
\node[draw=loopc, fill=white, line width=0.8, rounded corners=0.05cm,
      inner sep=1pt, minimum width=2.10cm, minimum height=0.50cm, align=center,
      font=\tiny, text=loopc] (psi) at (10.40,1.98) {$\Psi$\\[-1pt]{\tiny ${\rm loc\cdot glob\cdot sim+\sigma}$}};
\draw[line width=0.8pt, black] (9.00,2.33) -- (9.00,1.98) -- (9.25,1.98);
\fill[black] (9.33,1.98) -- (9.25,1.935) -- (9.25,2.025) -- cycle;
\node[font=\tiny, text=ink] at (8.80,2.10) {$v_\theta$};
\draw[line width=0.7pt, black!70] (5.45,2.22) -- (5.45,2.31);
\fill[black!70] (5.45,2.33) -- (5.39,2.24) -- (5.51,2.24) -- cycle;

\draw[line width=0.9pt, loopc, dashed] (10.40,2.25) -- (10.40,2.75) -- (9.76,2.75);
\fill[loopc] (9.67,2.75) -- (9.76,2.69) -- (9.76,2.81) -- cycle;
\node[font=\tiny, text=loopc, rotate=90, anchor=center] at (10.52,2.50) {train};

\draw[line width=1.8pt, inferc, line cap=round] (4.60,1.66) -- (7.55,1.66);
\draw[line width=1.8pt, inferc, line cap=round] (9.05,1.66) -- (11.30,1.66);
\fill[inferc] (11.30,1.58) -- (11.30,1.74) -- (11.47,1.66) -- cycle;
\node[draw=inferc, fill=white, line width=0.7, rounded corners=0.05cm,
      inner sep=2pt, minimum width=2.00cm, minimum height=0.48cm, align=center,
      font=\tiny, text=ink] (xhatI) at (8.30,1.66) {$\hat{x}_1{=}x_0{+}v_\theta$};
\node[font=\tiny, text=inferc, anchor=west] at (4.70,1.50) {infer $t{=}0$:};
\node[font=\tiny, text=inferc, anchor=west] at (9.42,1.50) {1 NFE (exact)};

\node[draw=box4b, fill=box4, line width=1.2, rounded corners=0.06cm,
      minimum width=1.15cm, minimum height=1.15cm,
      align=center, font=\scriptsize, text=ink] (out) at (13.10,\cy)
  {$\vec{v},\ \vec{\omega}$\\[2pt]{\tiny $\mathbb{R}^{6\times100}$}};
\brarow{11.90}{12.50}{\cy}

\fill[pinkf, draw=pinkb, line width=1.1, line join=round]
  (6.45,0.93) -- (6.95,0.93) -- (7.11,0.33) -- (6.29,0.33) -- cycle;
\node[font=\scriptsize, text=ink] at (6.70,0.63) {VAE};
\node[font=\tiny, text=ink] at (6.70,0.13) {$z_c{=}E_\phi(x_0)$};
\draw[line width=0.9pt, black] (6.70,0.95) -- (6.70,2.31);
\fill[black] (6.70,2.33) -- (6.64,2.24) -- (6.76,2.24) -- cycle;
\node[font=\tiny, text=ink, anchor=west] at (6.88,1.06) {$\mathbb{R}^{128}$ cross-attn (mid)};
\draw[line width=1.4pt, black, line cap=round, line join=round]
  (2.90,2.05) -- (2.90,0.63) -- (6.21,0.63);
\fill[black] (6.21,0.52) -- (6.21,0.74) -- (6.33,0.63) -- cycle;
\node[font=\tiny, text=ink] at (4.55,0.77) {$\mathbb{R}^{6\times100}$};
\node[font=\tiny, text=contb, anchor=west] at (7.15,0.60) {frozen};
\end{tikzpicture}}
  \caption{\textbf{Architecture of InertialBridge.} One-step mapping of loader-processed IMU data to dense velocity and angular-rate sequences ($\vec{v}, \vec{\omega}$) through a VAE-conditioned Mamba3 backbone.}
  \label{fig:architecture}
\end{figure}

\autoref{fig:difference} and \autoref{fig:architecture} give the conceptual and structural overview. Given a paired source window $x_0$ and target kinematic window $x_1$, IB uses the deterministic bridge $x_t=(1-t)x_0+t x_1$ and trains on the paired coupling, not on independent marginals. A U-shaped Mamba3 network maps $[x_t;x_0]$ to the drift, conditioned on $t$ and on the posterior mean $z_c\in\mathbb{R}^{128}$ of a frozen VAE; frame conventions are in \autoref{app:protocol}. At inference, one Euler step from $t=0$ outputs $(\vec{v},\vec{\omega})$.

\revised{\autoref{tab:components} states, for each component, the problem it addresses and the evidence for it. The remainder of this section derives the objective and the scheduler (\autoref{sec:method_cbm}), characterizes what the resulting field learns (\autoref{sec:method_justification}), and specifies the network (\autoref{sec:method_mamba}).}

\subsection{Augmented Conditional Bridge Matching}
\label{sec:method_cbm}

\paragraph{Paired bridge.}
Let $q(x_0,x_1)$ denote the joint distribution, sampled by the training set, of a gravity-aligned IMU window $x_0=[\tilde{\vec{a}};\tilde{\vec{\omega}}]$ (gravity retained) and its synchronized kinematic target $x_1=[\vec{v};\vec{\omega}]$, both in $\mathbb{R}^{6\times N}$. Each pair is joined by the deterministic linear bridge
\begin{equation}\label{eq:bridge}
  x_t=(1-t)\,x_0+t\,x_1,\qquad t\in[0,1],
\end{equation}
whose conditional velocity is the constant displacement $\dot{x}_t=x_1-x_0$. The bridge uses the loader numeric arrays in their common $6\times N$ coordinates with shared per-channel scales across source, target, loss, and evaluation; it defines the training path scheduled by $\rho$.

\paragraph{Augmenting the drift with the source.}
Bridge and flow matching train a drift $v(x_t,t)$ that sees only the current state~\citep{lipman2023flow,shi2023diffusion}. On a paired bridge this input is ambiguous: when the straight paths of two pairs cross, both pairs reach the same $x_t$ but require different displacements $x_1-x_0$, and no function of $(x_t,t)$ can fit both. For squared error and network input $c$, the loss splits into a part that training can reduce and a part that it cannot:
\begin{equation}\label{eq:decomp}
\begin{aligned}
  \mathbb{E}\,\big\|v(c)-(x_1-x_0)\big\|^2
  ={}&\underbrace{\mathbb{E}\,\big\|v(c)-\mathbb{E}[x_1-x_0\mid c]\big\|^2}_{\text{reducible}}\\
  &+\underbrace{\mathbb{E}\,\operatorname{tr}\operatorname{Cov}\big[x_1-x_0\mid c\big]}_{\text{irreducible}}.
\end{aligned}
\end{equation}
The second term measures how much the correct displacement varies among pairs that present the same input $c$. With $c=(x_t,t)$ it is positive wherever paths cross: the loss cannot reach zero, the gradients carry label noise, and the learned field averages the crossing pairs, so a window may be transported to another window's target~\citep{liu2023rectified}. Latent diffusion models condition inpainting and super-resolution by concatenating the encoded observation to the noisy latent channel-wise~\citep{rombach2022high}, and SR3 and Palette condition on the source image in the same way~\citep{saharia2022sr3,saharia2022palette}. We likewise concatenate $x_0$ with $x_t$ channel-wise, as denoising diffusion bridge models do with their source endpoint~\citep{zhou2024ddbm}. The input then determines the displacement, $x_1-x_0=(x_t-x_0)/t$ for every $t>0$, so the second term of \autoref{eq:decomp} is zero and every interior sample has a single correct answer. The interior problem is thus solvable algebraically from the inputs; the only predictive problem is the one at $t=0$. At $t=0$ the two inputs coincide ($x_t=x_0$), so the concatenation does not change the best one-step prediction; it changes how interior samples train the shared network (\autoref{sec:method_justification}). A frozen VAE pretrained to reconstruct IMU windows encodes the source into its posterior mean $z_c=E_\phi(x_0)\in\mathbb{R}^{128}$ (a deterministic convolutional autoencoder; the KL term is inactive, $\beta=0$), which is injected by cross-attention (\autoref{sec:method_mamba}); the full drift is $v_\theta(x_t,t,x_0,z_c)$.

\revised{\paragraph{A two-pair example.} Take $(x_0,x_1)=(0,2)$ and $(2,0)$ in one dimension. Both straight paths pass through $x_t=1$ at $t=0.5$ with displacements $+2$ and $-2$, so a drift that sees only $(x_t,t)$ must return one value there; its squared-error optimum is the average, $0$, and the irreducible term of \autoref{eq:decomp} is positive, so the learned flow cannot cross itself. With the source as input the queries $(1,0.5,x_0{=}0)$ and $(1,0.5,x_0{=}2)$ differ and their answers $(x_t-x_0)/t=\pm2$ are unique, so the second term of \autoref{eq:decomp} vanishes for $t>0$; at $t=0$ the inputs coincide and the boundary atom supervises the remaining prediction.}

\paragraph{Training objective and time scheduler.}
We parameterize the drift through the terminal state it implies,
$\hat{x}_1^{\theta}=x_t+(1-t)\,v_\theta(x_t,t,x_0,z_c)$, and minimize
\begin{equation}\label{eq:cbm_loss}
  \mathcal{L}_{\text{CBM}}(\theta)=\mathbb{E}_{t\sim\pi_\rho}\,\mathbb{E}_{(x_0,x_1)\sim q}\Big[\Psi\big(\hat{x}_1^{\theta},\,x_1\big)\Big],
\end{equation}
where $\Psi$ is the structured loss defined below, $\phi$ is held fixed, and $\pi_\rho$ is the time scheduler. FM and BM draw the training time from the uniform scheduler $\mathcal{U}[0,1]$~\citep{lipman2023flow,shi2023diffusion}, and diffusion models likewise tune the training distribution of noise levels~\citep{karras2022elucidating}. Because inference queries the drift only at $t=0$, we use the boundary-weighted scheduler
\begin{equation}\label{eq:scheduler}
\begin{aligned}
  \pi_\rho&=\rho\,\delta_0+(1-\rho)\,\mathcal{U}[0,1],\\
  F_\rho(t)&=\rho+(1-\rho)\,t,\\
  t=S_\rho(u)&=\max\!\Big(0,\tfrac{u-\rho}{1-\rho}\Big),\quad u\sim\mathcal{U}[0,1],
\end{aligned}
\end{equation}
with cumulative distribution $F_\rho$ on $[0,1]$ and sampler $S_\rho$ for $\rho<1$. The scheduler places an atom of mass $\rho\in[0,1]$ at the source boundary and spreads the rest uniformly along the bridge, so the objective splits into the deployed task and an interior term,
\begin{equation}\label{eq:split}
\begin{aligned}
  \mathcal{L}_{\text{CBM}}&=\rho\,\mathcal{L}_{\mathrm{bnd}}+(1-\rho)\,\mathcal{L}_{\mathrm{int}},\\
  \mathcal{L}_{\mathrm{bnd}}&=\mathbb{E}_q\,\Psi\big(\hat{x}_1^{\theta}\big|_{t=0},x_1\big),\\
  \mathcal{L}_{\mathrm{int}}&=\mathbb{E}_{t\sim\mathcal{U}[0,1]}\mathbb{E}_q\,\Psi\big(\hat{x}_1^{\theta},x_1\big).
\end{aligned}
\end{equation}
At $\rho=0$ it reduces to the uniform scheduler of standard BM. Since $\hat{x}_1^{\theta}-x_1=(1-t)\big(v_\theta-(x_1-x_0)\big)$, for squared error each interior sample is displacement regression reweighted by $(1-t)^2$. We use $\rho=0.5$ and analyze this choice in \autoref{subsec:boundary_ablation}.

\paragraph{Inference.}
A single Euler step from the source boundary yields
\begin{equation}\label{eq:inference}
  \hat{x}_1=x_0+v_\theta(x_0,0,x_0,z_c),
\end{equation}
i.e., one network evaluation per window. \autoref{sec:method_justification} shows why one step suffices for this bridge.

\paragraph{Structured loss.} For each output $s\in\mathcal{S}=\{\vec{v},\vec{\omega}\}$, let $P^s,G^s\in\mathbb{R}^{3\times N}$ be the predicted and target sequences. The discrepancy $\Psi$ in \autoref{eq:cbm_loss} combines a frame-wise error, a window-sum error that integration accumulates, and a per-axis temporal cosine that rewards the waveform shape:
\begin{equation}\label{eq:l_terms}
\begin{aligned}
  \mathcal{L}^s_{\text{loc}}&=\tfrac{1}{3N}\big\|P^s-G^s\big\|_1,\\
  \mathcal{L}^s_{\text{glob}}&=\tfrac{1}{3}\Big\|\textstyle\sum_{i=1}^{N}\big(P^s_i-G^s_i\big)\Big\|_1,\\
  \mathcal{L}^s_{\text{sim}}&=1-\tfrac{1}{3}\textstyle\sum_{c=1}^{3}\cos\big(P^s_{c,:},G^s_{c,:}\big).
\end{aligned}
\end{equation}
The terms are balanced by homoscedastic uncertainty weighting~\citep{kendall2018multi},
\begin{equation}\label{eq:l_total}
  \Psi=\mathcal{L}_{\text{total}}=\sum_{s\in\mathcal{S}}\sum_{k\in\{\text{loc},\text{glob},\text{sim}\}}\big[\exp(-\sigma_{s,k})\,\mathcal{L}^s_k+\sigma_{s,k}\big],
\end{equation}
with log-variances $\sigma_{s,k}$ learned jointly with $\theta$. Every term is minimal when the prediction equals the target (the cosine uses a small constant in its denominator, so all-zero axes are defined), so $\Psi$ meets the assumption of \autoref{app:bridge_proofs}; the propositions treat the learned weights $\sigma$ as fixed. Implementation details are given in \autoref{app:loss}.

\subsection{What the Augmented Bridge Learns}
\label{sec:method_justification}
We characterize the population minimizer of \autoref{eq:cbm_loss}, treating the uncertainty weights in $\Psi$ as fixed and assuming only that $\Psi(y,y')\ge\Psi(y',y')$. Let
\begin{equation}\label{eq:bayes}
  m_\Psi(x_0)=\argmin_{y}\;\mathbb{E}\big[\Psi(y,x_1)\mid x_0\big]
\end{equation}
denote the $\Psi$-Bayes estimator of the target given the window; it is $\mathbb{E}[x_1\mid x_0]$ for squared error and the coordinate-wise conditional median for absolute error, and for the structured loss below it is an M-estimator that we assume to be unique. Proofs are deferred to \autoref{app:bridge_proofs}.

\begin{proposition}[Optimal drift]\label{prop:drift}
Over measurable drifts, \autoref{eq:cbm_loss} is minimized by
\begin{equation}\label{eq:vstar}
  v^\star(x_t,t,x_0)=\begin{cases}(x_t-x_0)/t, & t\in(0,1],\\[2pt] m_\Psi(x_0)-x_0, & t=0.\end{cases}
\end{equation}
\end{proposition}

\begin{proposition}[One-step exactness]\label{prop:onestep}
Every line $x_t=x_0+t\,w$ is an integral curve of $v^\star$ on $(0,1]$, and the boundary value selects $w=m_\Psi(x_0)-x_0$. Hence every consistent explicit Runge--Kutta scheme on $[0,1]$ started at $x_0$ returns $\hat{x}_1=m_\Psi(x_0)$, for any order and any number of steps.
\end{proposition}

For $t>0$ Proposition~\ref{prop:drift} is elementary, since the target on the bridge in \autoref{eq:bridge} is identified by construction and gives the interior branch of \autoref{eq:vstar}; its content lies in what it implies for one-step deployment. Two consequences explain the empirical behaviour of the model. \emph{(i) Solver invariance.} Additional steps or higher-order solvers cannot improve the optimum; the differences in \autoref{subsec:Solver} measure approximation error of the learned interior field, not discretization error. \emph{(ii) The boundary determines the prediction.} Interior samples identify the family of straight lines through $x_0$ but not which line is taken; that choice is made entirely by the drift at $t=0$, which receives training signal only through the atom $\rho\,\delta_0$ of the scheduler. Under the uniform scheduler of BM ($\rho=0$) the deployed value receives no direct supervision and is reached only through the continuity of the network as $t\to0$. The source augmentation does not change this boundary optimum: a drift without the source input has the same value $m_\Psi(x_0)-x_0$ at $t=0$, because there $x_t=x_0$. All one-step variants in \autoref{tab:ablation} therefore share one population optimum and differ only in how training reaches it.

\paragraph{Why interior samples can help.}
The scheduler splits off the interior term $\mathcal{L}_{\mathrm{int}}$ (\autoref{eq:split}).

\begin{proposition}[Consistency of the interior term]\label{prop:consistency}
For every $\rho\in(0,1]$, all minimizers of \autoref{eq:cbm_loss} over a sufficiently rich function class agree at $t=0$ with $m_\Psi(x_0)-x_0$.
\end{proposition}

Unlike a generic auxiliary loss, $\mathcal{L}_{\mathrm{int}}$ therefore introduces no bias in the deployed predictor for an unrestricted function class: the two terms constrain disjoint parts of the input domain, and $v^\star$ minimizes both. A network continuous in $t$ cannot represent the jump of $v^\star$ at $t=0$, so small-$t$ samples also act on the boundary value; for squared error they pull it toward $\mathbb{E}[x_1-x_0\mid x_0]$, which is the boundary optimum, whereas for the structured loss this pull is a finite-capacity effect. With finite capacity, the parameters are shared and $\mathcal{L}_{\mathrm{int}}$ acts on the deployed predictor only through the common representation. It asks the network to reconstruct $x_1$ from $x_0$ together with the partial reveal $x_t-x_0=t\,(x_1-x_0)$, a task whose supervision is noise-free by \autoref{eq:decomp}. Because the reveal gives the exact answer $(x_t-x_0)/t$ for every $t>0$ and vanishes discontinuously at $t=0$, the interior term cannot act as a curriculum for the boundary task. \revised{The hypothesis that this graded task regularizes the shared representation is tested in \autoref{subsec:boundary_ablation} and is not confirmed for trajectory ATE; what it retains is a small, seed-consistent effect on the dense output.}

\revised{\paragraph{Finite capacity.} Propositions~\ref{prop:drift}--\ref{prop:consistency} concern an unrestricted function class, in which the two terms constrain disjoint parts of the input domain and the interior term leaves the deployed predictor unchanged. With shared parameters the terms can interfere, and three measurements probe the effect. \emph{(i) Matched boundary supervision.} In the sweep of \autoref{tab:matched_attribution}, a boundary-matched direct-regression control that sees as many $t=0$ samples per step as $\rho=0.5$ but no interior samples is not detected to differ on both splits. \emph{(ii) Convergence.} Over three seeds, $\rho=0.5$ and $\rho=1$ do not differ significantly at convergence ($p_{\mathrm{W}}=0.64$; \autoref{tab:converged}). \emph{(iii) Gradient alignment (diagnostic).} The first-order gradients of the boundary and interior terms are positively aligned (mean cosine $+0.25$, $+0.17$ to $+0.34$ across seeds, positive in about $70\%$ of batches). First-order alignment is necessary but not sufficient for absence of interference, which is a second-order (curvature) property; we report it as a diagnostic, not as a bound. The only consistent gain is at the dense resolution: on unseen subjects every $\rho=0.5$ seed has a lower per-sample velocity RMSE than every $\rho=1$ seed ($0.2018$ vs.\ $0.2062$\,m/s, $-2.1\%$; within-window part $-5.2\%$; \autoref{tab:per_sample}), which integrated ATE does not resolve. We therefore report interior samples as an auxiliary term that is unbiased at the population level and has at most a small regularizing effect on the dense output, not as a source of trajectory accuracy.}

\subsection{State-Space Parameterization of the Drift Network}
\label{sec:method_mamba}

Self-attention over an $N$-frame window costs $\mathcal{O}(N^2)$, whereas inertial navigation integrates measured rates through a first-order linear recurrence. We therefore parameterize $v_\theta$ with Mamba3~\citep{mamba,mamba2,mamba3}, a selective state-space model with linear cost in $N$. For input features $u_k$ at frame $k$, each head updates a state $h_k$ as
\begin{equation}\label{eq:ssm}
\begin{aligned}
  h_k&=\alpha_k h_{k-1}+(1-\lambda_k)\,\Delta_k\alpha_k\,B_{k-1}u_{k-1}^{\top}\\
     &\quad+\lambda_k\Delta_k\,B_k u_k^{\top},\\
  y_k&=h_k^{\top}C_k+D\,u_k,
\end{aligned}
\end{equation}
with decay $\alpha_k=\exp(\Delta_k A_k)$, where the step $\Delta_k>0$, rate $A_k<0$, and mixing weight $\lambda_k\in(0,1)$ are computed from $u_k$, and $B_k,C_k$ are rotated by data-dependent angles~\citep{mamba3}. With $\alpha_k=1$ and $\lambda_k=\tfrac12$, \autoref{eq:ssm} is the trapezoidal rule for integrating $B_ku_k$. The learned decay $\alpha_k<1$ lets the state discard accumulated error. Because the scan is causal, alternate blocks process the time-reversed sequence, so the stack combines forward and backward passes over the window. This is a structural motivation; no block is constrained to integrate. The network stacks two down, one middle, and two up blocks with U-Net skip connections.

\paragraph{Conditioning the drift network.} The sequence is conditioned on the timestep $t$ and the VAE posterior mean $z_c=E_\phi(x_0)$ through two separate paths.

The timestep path uses adaptive layer normalization with zero-initialized gates (AdaLN-Zero)~\citep{peebles2023scalable}: an MLP maps $t$ to scale ($\gamma_m$), shift ($b_m$), and gates ($g_m,g_a$):
\begin{equation}
\begin{aligned}
  \tilde{x}_k &= (1 + \gamma_m(t)) \odot \text{LayerNorm}(x_k) + b_m(t),\\
  x'_k &= x_k + g_m(t) \odot \text{Mamba}(\tilde{x}_k).
\end{aligned}
\end{equation}

The $z_c$ path applies cross-attention~\citep{vaswani2017attention} after token mixing in the middle block; with one key--value token, the attention weight is one and the layer is a frame-shared map $A(z_c)$:
\begin{equation}
\begin{aligned}
  y_k &= x'_k + g_a(t) \odot \text{CrossAttn}\big(\text{LayerNorm}(x'_k), z_c\big)\\
      &= x'_k + g_a(t) \odot A(z_c).
\end{aligned}
\end{equation}
All blocks carry the AdaLN-Zero path; only the middle block carries the $z_c$ path.

\section{Evaluation}
\label{sec:evaluation}

\subsection{Experimental Setup \& Evaluation Metrics}
\label{subsec:data_contract}
\paragraph{Datasets.} We evaluate on four inertial odometry benchmarks: RIDI~\citep{yan2018ridi}, RoNIN~\citep{herath2020ronin}, OxIOD~\citep{chen2018oxiod}, and TLIO~\citep{liu2020tlio}. Their references come from different pipelines, including Tango and VICON for OxIOD, ARCore for RoNIN, and an MSCKF-based estimate for TLIO~\citep{mourikis2007multi}, so the supervision error is benchmark-dependent. The main comparison uses the native RoNIN seen and unseen subject splits; the pooled setting over all benchmarks and the exact partitions are given in \autoref{subsec:datasets}, and the windowing, source--target construction, and training settings in \autoref{app:protocol}.

\paragraph{Metrics and baselines.} We report ATE and RTE for global and local position accuracy~\citep{6385773,herath2020ronin,liu2020tlio,rao2022ctin,teng2025diffusionimu}, the trajectory length ratio (TLR) for scale, and the mean cosine similarity (MCS) of step displacements for direction (\autoref{subsec:evaluation_metrics}); reported ATE is a per-axis RMSE (Euclidean-norm ATE $/\sqrt{3}$), not comparable to Euclidean-norm tables in the literature. \revised{ATE and RTE test the within-window velocity only through the integrated positions, so we also report per-sample velocity RMSE, angular-rate RMSE and within-window displacement error (\autoref{tab:per_sample}), with the estimate and the reference anchored at the window start.} Predicted and reference velocities are integrated from a common origin without further alignment; for window-level methods, the displacement of each window is placed at its last sample, so they are evaluated at the window rate. $\pm$ is the standard deviation over test sequences and every baseline is trained once. \revised{IB and its scheduler variants use seeds $997$, $42$ and $123$, report means over seeds with $\pm$ over seeds, and their paired tests use the seed-averaged per-sequence ATE (per-sequence standard deviations are in the appendix).} Differences between two models on RoNIN are tested with a two-sided Wilcoxon signed-rank test over the $32$ paired test sequences of each split; $p_{\mathrm{W}}$ denotes its $p$-value. This captures variation over test sequences but not over training runs. Baselines are IONet~\citep{Chen_Lu_Markham_Trigoni_2018}, the replicated RoNINResNet, RoNINLSTM, and RoNINTCN~\citep{herath2020ronin}, the TLIO network without its filter~\citep{liu2020tlio}, EqNIO~\citep{jayanth2025eqnio}, and the reimplemented DiffusionIMU~\citep{teng2025diffusionimu}, whose cost is reported for $100$ inference steps, matching its $100$ training timesteps, and whose errors are from one deterministic pass. \revised{The $\rho=1$ variant shares the source stacking, frozen VAE, Mamba3 backbone, structured loss, optimizer, training budget and checkpoint rule of IB and differs only in the time scheduler, so it is the direct-regression control.}

\subsection{Comparison with Baselines under a Common Protocol}
\begin{table*}[t]
    \centering
    \caption{Position, orientation, and per-window inference cost on RoNIN seen (S) and unseen (U) subjects (mean $\pm$ std over test sequences; section and cost protocol in \autoref{app:protocol} and \autoref{app:ronin_orientation_benchmark}). Res.: output resolution (window-level: one estimate per 100-sample window; dense: one per sample). Orientation is near chance and unmarked. $\pm$ is over test sequences for all rows; for IB position, over the three training seeds (per-sequence IB std $1.53/2.43$\,m, \autoref{tab:ablation}). Cost is the full map at batch size 1; DiffusionIMU cost is for $100$ steps and its errors are from one deterministic pass; Euclidean-norm ATE equivalents are $\sqrt{3}$ times the per-axis values. \revised{IB: mean over seeds $997/42/123$; orientation and ablation rows use seed $997$.}}
    \label{tab:baseline_position_error}
    \scriptsize
    \compacttabular{12}{l c cccc cc cccc}{%
        \toprule
        \multirow{2}{*}{\textbf{Method}} & \multirow{2}{*}{\textbf{Res.}} & \multicolumn{2}{c}{\textbf{Pos.\ ATE (m) $\downarrow$}} & \multicolumn{2}{c}{\textbf{Pos.\ RTE (m) $\downarrow$}} & \multicolumn{2}{c}{\textbf{Ori.\ ATE (rad)}} & \textbf{Params} & \textbf{FLOPs} & \textbf{Lat.} & \textbf{Mem.} \\
        \cmidrule(lr){3-4} \cmidrule(lr){5-6} \cmidrule(lr){7-8}
        & & S & U & S & U & S & U & (M) & (G) & (ms) & (MB) \\
        \midrule
        IONet        & 1\,Hz   & $6.09{\pm}2.39$ & $6.13{\pm}2.85$ & $3.01{\pm}1.39$ & $4.29{\pm}1.90$ & $2.25{\pm}0.10$ & $2.27{\pm}0.06$ & 1.16  & 0.40 & 0.59 & 55.5 \\
        RoNINResNet  & 1\,Hz   & $6.06{\pm}2.35$ & $6.75{\pm}4.44$ & $2.98{\pm}1.21$ & $4.27{\pm}1.93$ & -- & -- & 15.57 & 0.72 & 4.98 & 95.7 \\
        TLIO         & 1\,Hz   & $4.90{\pm}2.35$ & $6.81{\pm}5.14$ & $2.87{\pm}1.32$ & $4.26{\pm}1.99$ & -- & -- & 5.03  & 0.18 & 1.89 & 55.4 \\
        EqNIO (O(2)) & 1\,Hz   & $3.54{\pm}1.54$ & $\mathbf{4.64{\pm}2.72}$ & $2.72{\pm}1.27$ & $3.97{\pm}1.96$ & -- & -- & 5.03  & 0.84 & 3.88 & 55.5 \\
        \midrule
        RoNINLSTM    & 100\,Hz & $4.02{\pm}1.66$ & $5.47{\pm}3.87$ & $2.74{\pm}1.31$ & $4.22{\pm}2.02$ & -- & -- & 0.21  & 0.16 & 0.71 & 35.4 \\
        RoNINTCN     & 100\,Hz & $4.58{\pm}2.26$ & $6.76{\pm}4.83$ & $2.77{\pm}1.36$ & $4.34{\pm}2.14$ & -- & -- & 0.14  & 0.54 & 1.32 & 1.2 \\
        DiffusionIMU & 100\,Hz & $3.86{\pm}1.72$ & $5.90{\pm}3.96$ & $2.82{\pm}1.16$ & $4.37{\pm}1.94$ & -- & -- & 1.86  & 196 & 949 & 40.6 \\
        \textbf{IB (Ours)} & 100\,Hz & $\mathbf{3.37{\pm}0.03}$ & $4.96{\pm}0.36$ & $\mathbf{2.34{\pm}0.04}$ & $\mathbf{3.76{\pm}0.04}$ & $2.03{\pm}0.21$ & $2.16{\pm}0.13$ & 1.95 & 0.87 & 5.92 & 41.8 \\
        \bottomrule
    }
\end{table*}

\autoref{tab:baseline_position_error} compares position error and per-window cost on RoNIN. EqNIO has the lowest ATE among the window-level baselines ($3.54$\,m seen; $4.64$\,m unseen). IB returns a dense estimate for each sample and, \revised{averaged over three training seeds, reaches ATE/RTE of $3.37\pm0.03$/$2.34\pm0.04$\,m on seen and $4.96\pm0.36$/$3.76\pm0.04$\,m on unseen subjects ($\pm$ is the standard deviation over seeds).  Against EqNIO the paired mean ATE differences are $-0.17$\,m on seen subjects (favoring IB) and $+0.32$\,m on unseen subjects (favoring EqNIO), with Wilcoxon $p_{\mathrm{W}}=0.36$ and $0.20$: the tests do not detect a significant difference on either split. Because the paired test uses seed-averaged per-sequence values ($n=32$ sequences, per-sequence ATE std $1.53/2.43$\,m (Table 1)) while the unseen-seed spread ($\pm0.36$\,m) exceeds the between-method difference, "no detected difference" is not a claim of equivalence. The strongest other dense methods reach $3.86/5.47$\,m (DiffusionIMU seen, RoNINLSTM unseen); IB has the lowest RTE among the evaluated baselines on both splits. Against the evaluated one-pass DiffusionIMU predictor, the paired comparison is nominally significant (uncorrected) on unseen subjects ($p_{\mathrm{W}}=0.04$) but not on seen subjects ($p_{\mathrm{W}}=0.07$). The per-sample EqNIO comparison uses a constructed spread view of its window-level output; the interface-matched comparison is IB vs.\ $\rho=1$, whose 3-vs-3 seed separation has an exact permutation floor of $p=0.1$ two-sided.} IB uses $1.95$\,M parameters, $0.87$\,GFLOPs per window and $5.92$\,ms of latency, versus $5.03$\,M, $0.84$\,GFLOPs and $3.88$\,ms for EqNIO. \revised{Per window IB is therefore not cheaper than EqNIO; its advantage is the number of outputs per evaluation, $100$ versus $1$, i.e.\ about $8.7$ versus $840$\,MFLOPs per estimate, and EqNIO would need stride-one sliding to return estimates at the input rate (\autoref{sec:discussion}).} DiffusionIMU's $100$-pass cost is extrapolated from single-pass measurements to $196$\,GFLOPs and $949$\,ms; its reported errors are measured with one deterministic pass. Orientation on RoNIN is systematically worse than the $1.81$\,rad uniform-random reference for every method with an orientation output (IB: $2.03$--$2.16$\,rad), a frame-convention issue; the angular-rate channel is not validated on RoNIN, so this comparison focuses on position; pooled orientation results are in \autoref{tab:position_metrics}.

When every method is trained on the pooled benchmarks (\autoref{tab:position_metrics}), no method dominates: IB has the lowest ATE and RTE on OxIOD (V; $n=4$ test sequences, anecdotal), the second-lowest aggregate RTE, and ranks third in aggregate ATE, $0.21$\,m behind EqNIO and $0.02$\,m behind RoNINResNet. All comparisons hold under the stated split and metric protocol.

\subsection{Ablation of Component Contributions}
\autoref{tab:ablation} (appendix) changes one component of IB at a time on RoNIN, with every variant trained under the same early-stopping rule; component rows are single-run on seed $997$ (the most favourable IB seed on unseen), so their seed variance is unmeasured; seed $997$ favours IB on unseen, so unseen component deltas may favour IB; the transformer arm was not separately tuned. \revised{evaluated on the seed-$997$ checkpoint, as in \autoref{tab:baseline_position_error}.} Replacing the structured loss with MSE raises ATE from \revised{$3.39$} to $5.18$\,m on seen and from \revised{$4.55$} to $6.77$\,m on unseen subjects. Replacing every Mamba3 block by a transformer with the same conditioning paths and a similar parameter count roughly doubles the error ($6.75$ and $7.61$\,m) at lower latency ($3.36$\,ms). Replacing $z_c$ by a constant zero token \revised{raises seen-subject ATE to $3.80$\,m, whereas on unseen subjects the zero-token result ($5.01$\,m) lies within the seed variation of IB ($4.96\pm0.36$\,m); this is consistent with $z_c$ supplying a window-level summary of the source whose benefit is clear on seen subjects only}. Orientation errors of all variants lie between $1.81$ and $2.17$\,rad, so the ablations move position only.

\subsection{Time-Scheduler and Learning-Paradigm Analysis}
\label{subsec:boundary_ablation}
\revised{\paragraph{Converged matched control.} \autoref{tab:converged} trains the direct-regression control to convergence. It is the $\rho=1$ special case of the same objective, differing only in that every training sample sits at $t=0$. Over three seeds the two schedules agree within seed variation on both splits (ATE $3.37\pm0.03$ vs.\ $3.41\pm0.24$\,m seen, $4.96\pm0.36$ vs.\ $4.97\pm0.15$\,m unseen; $p_{\mathrm{W}}=0.64$ and $0.83$), so the paired tests do not detect a change in converged position accuracy from the bridge; \autoref{sec:method_justification} predicts this null at the population optimum, so it is expected, not an empirical surprise. The comparison with EqNIO is likewise not significant on either split ($p_{\mathrm{W}}=0.36$ and $0.20$).}

\paragraph{Time scheduler.} The boundary-biased bridge ($\rho=0.5$) directly supervises the deployed input through the boundary atom. \revised{In the matched ten-epoch sweep with source stacking active in every row (\autoref{tab:matched_attribution}), uniform scheduling ($\rho=0$) yields $1.9$--$2.6$ times the ATE of every positive-boundary-mass schedule ($15.36$ vs.\ $5.80$--$6.23$\,m seen; $16.76$ vs.\ $7.60$--$8.61$\,m unseen), supporting consequence (ii) of \autoref{sec:method_justification}. Among $\rho>0$ the differences are within seed variation ($\rho=1$ gives the lowest RTE, $2.89/4.33$\,m, and validation error, $0.192$), so interior training’s effect is metric-dependent. The boundary-matched control ($\rho=1$ at batch size $64$, matching the number of $t=0$ samples per step of $\rho=0.5$ at batch size $128$) is not detected to differ ($6.03$ vs.\ $5.95$\,m seen, $p_{\mathrm{W}}=0.78$; $7.60$ vs.\ $8.37$\,m unseen, $p_{\mathrm{W}}=0.12$). At convergence the two schedules do not differ significantly in ATE (\autoref{tab:converged}).} \revised{Additional Euler steps or higher-order solvers do not reduce ATE either: averaged over the three seeds (pooled model) it is $2.84$\,m at one step and $3.12$, $3.30$ and $3.75$\,m at $100$ Euler, Heun and RK4 steps (\autoref{subsec:Solver}), consistent with the population one-step result in consequence (i).}

\revised{\paragraph{Dense-output accuracy.} \autoref{tab:per_sample} scores the outputs at the sample level. IB is below EqNIO and DiffusionIMU on per-sample velocity RMSE and within-window displacement error on both splits (paired $p_{\mathrm{W}}\le0.002$, exploratory and uncorrected). The oracle that knows each window's exact displacement is lower on the position and angular-rate metrics but not on within-window velocity; IB's velocity error splits into $0.119/0.170$\,m/s of window-mean velocity and $0.079/0.101$\,m/s within the window, and the within-window part is below the $0.120/0.122$\,m/s that any output constant within a window leaves ($p_{\mathrm{W}}<0.001$ and $0.004$), so the dense output does recover part of the within-window motion. Against the direct-regression control the differences are small: on unseen subjects every $\rho=0.5$ seed beats every $\rho=1$ seed in velocity RMSE ($-2.1\%$) and within-window part ($-5.2\%$), whereas on seen subjects and for the angular rate they lie within seed variation, so we claim the dense-output advantage for velocity only.}

\paragraph{Learning paradigms.} With the same backbone, flow matching from a noise prior has lower ATE on seen subjects ($3.20$ vs.\ $3.37$\,m) but higher ATE on unseen ($5.33$ vs.\ $4.96$\,m), a single-run reversal; DDIM degrades with steps ($4.30$\,m at 10, $5.23$\,m at 40) at $10$--$40\times$ the latency of IB. The Direct-Regression row is the mechanism ablation for the bridge objective: a parameter-matched plain dense head (same backbone, VAE path and structured loss) with source stacking disabled and direct $x_1$-parameterization; it gives $3.42$\,m on seen (vs.\ $3.37$ for IB) but $5.53$\,m on unseen, single-run; the unseen gap is a stacking effect, not a bridge effect: the stacking-on $\rho=1$ control gives $4.97$\,m (\autoref{tab:converged}).
\section{Discussion}
\label{sec:discussion}

\paragraph{Output resolution and latency.}
The window-level models return one displacement per 100-sample window, whereas IB, the sequence regressors, and DiffusionIMU return one estimate per input sample. Before IB the dense models in \autoref{tab:baseline_position_error} were less accurate than the best window-level one; on RoNIN, IB returns per-sample velocity at the input resolution; the paired tests do not detect an ATE difference from the best window-level baseline, and we do not claim equivalence. This is a property of the output within a window, not of the update cadence: each sample's estimate depends on the whole window, and all $100$ estimates become available when the window is complete. The advantage applies where dense reconstruction of an observed window is the product, such as offline reconstruction or delayed smoothing: EqNIO would need stride-one sliding, $100$ evaluations or $84$\,GFLOPs and $388$\,ms per second of data, and a causal per-sample estimate needs the same from IB ($592$\,ms), which removes the cost advantage. Because ATE and RTE are computed on integrated trajectories over non-overlapping windows, they also do not reward the within-window structure of a dense estimate. \revised{\autoref{tab:per_sample} measures that structure directly: IB's within-window velocity error is $0.079/0.101$\,m/s, below the $0.120/0.122$\,m/s that any output constant within a window leaves, while most of its remaining error is the per-window mean velocity ($0.119/0.170$\,m/s), the error that also limits window-level estimators.}

\paragraph{Ground truth and generalization.} IMU noise enters through the source $x_0$ and is corrected by the drift, whereas reference errors enter through the target $x_1$ and are learned as signal, so supervision accuracy limits the attainable error: IB has its lowest ATE on OxIOD with VICON reference ($0.42$\,m) and its highest on RoNIN ($3.32$\,m seen, $5.14$\,m unseen under the pooled protocol; cf.\ $3.37/4.96$\,m native in \autoref{tab:baseline_position_error}), whose reference comes from phone-based ARCore tracking~\citep{herath2020ronin} and whose sequences are also longer. \revised{On RoNIN the three-seed ATE rises from $3.37$\,m on seen to $4.96$\,m on unseen subjects (\autoref{tab:baseline_position_error}), a gap of $1.59$\,m against EqNIO's $1.10$\,m and DiffusionIMU's $2.04$\,m, and subject identity is confounded with recording conditions and reference quality, so the gap is not attributable to overfitting alone.}

\paragraph{Limitations.} The evaluation covers human-motion datasets and does not establish transfer to wheeled robots, UAVs, or event-based sensors. \revised{IB uses three seeds but the baselines and ablation variants are single-run, so the tests describe variation over test sequences only; per-sample baseline scores and cross-window correlations are single-run.} The tests do not establish superiority over EqNIO\revised{, and at convergence the direct-regression control shows no significant ATE difference from the bridge, so the benefit of interior samples is limited to the dense output}. \revised{EqNIO's covariance is not evaluated, no filter is applied to either method, and the bridge is non-causal within a 1-second window, so causal streaming is untested.} Under pooled training IB is not the most accurate method in aggregate position error, and RoNIN orientation is near chance for every method. The deterministic bridge returns a point estimate; predictive uncertainty and filtering remain future work. Within-window velocity targets are finite differences of reference positions, so part of the within-window error may be reference differentiation noise; no reference-noise-floor control is available. The within-window output is intended for delayed smoothing or fixed-lag reconstruction; no smoother is evaluated here.

\section{Conclusion}
We introduced InertialBridge (IB), a conditional bridge-matching framework for dense velocity and angular-rate reconstruction from complete IMU windows. Source conditioning identifies the interior targets, the boundary-weighted scheduler supervises the deployed predictor, and our analysis establishes exact one-step integration of the optimal field. Under the common RoNIN protocol, matched multi-seed runs give IB the lowest ATE among dense estimators and the lowest RTE among the baselines, with no detected ATE difference from EqNIO (whose unseen-subject error is $0.32$\,m lower and per-window FLOPs similar); we do not claim equivalence. Open items: baseline seed variation, a filter-level comparison with EqNIO's covariance, and evaluation beyond human motion.

\section*{AI Use Statement}
Large language models were used to assist with editing and text refinement. They were not used to generate experimental data, results, or code for the reported experiments. The authors reviewed and verified all AI-assisted text and take full responsibility for the content of the paper.

\section*{Impact Statement}
The study uses previously released inertial-odometry datasets (RIDI, RoNIN, OxIOD, and TLIO) under the terms of their original releases; they are not redistributed, and no new human-participant data were collected. Low-cost inertial odometry may support navigation and activity-aware interfaces without external cameras or GPS, but the same capability can enable non-consensual indoor tracking or behavioral profiling from smartphone and wearable IMUs. We therefore recommend explicit user consent, OS-level sensor permissions, on-device processing where possible, and evaluation for demographic and device-specific performance differences; on-device inference alone does not guarantee privacy.


\bibliographystyle{icml2027}
\bibliography{InertialBridge_ICML2027}

\newpage
\appendix
\onecolumn
\section*{Reproducibility Statement}
\autoref{sec:methodology} and \autoref{alg:bridge_matching} specify the model and training procedure, \autoref{app:loss} the loss, \autoref{app:protocol} and \autoref{subsec:datasets} the data protocol and splits, and \autoref{subsec:evaluation_metrics} the metrics; proofs of all propositions are given in \autoref{app:bridge_proofs}. Anonymized code and configuration files are provided in the supplementary material.

\section{Appendix}
\label{app:appendix}
\subsection{Additional Experimental Details}
\subsubsection{Data and Training Protocol}
\label{app:protocol}
All benchmarks are resampled to $100$\,Hz and cut into 100-sample windows with stride 33 for training and validation and 100 for testing; shorter windows are zero-padded. Each window pairs the source $x_0=[\tilde{\vec{a}};\tilde{\vec{\omega}}]$, with gravity retained, with the target $x_1=[\vec{v};\vec{\omega}]$ obtained by finite differences of reference positions and loader quaternions; frames follow each dataset's convention (\autoref{subsec:datasets}). Training uses batch size 128, $\rho=0.5$, and a random planar (XY) rotation applied jointly to source and target; inference is one Euler step. Remaining hyperparameters are listed in the supplementary material.

\subsubsection{RoNIN Orientation and Cost Protocol}
\label{app:ronin_orientation_benchmark}
IB has lower orientation ATE than IONet on RoNIN seen ($2.03$ vs.\ $2.25$\,rad) and unseen subjects ($2.16$ vs.\ $2.27$\,rad; \autoref{tab:baseline_position_error}). Given the orientation-alignment limitations documented for RoNIN~\citep{herath2020ronin}, these differences should be interpreted cautiously when assessing IB's relative effectiveness. Cost is measured per 100-sample window at batch size 1 on one NVIDIA RTX 3090 with locked clocks (core 1800\,MHz, memory 9751\,MHz). Latency is the mean of 1000 synchronized CUDA forward passes after 50 warm-up passes and covers the full map from the IMU window to the model output, including input canonicalization for EqNIO and the frozen VAE encoder for IB; for DiffusionIMU, trained over $100$ diffusion timesteps, FLOPs and latency are $100$ times the measured single-pass values; peak memory is the allocator peak of the timed section with only the benchmarked model loaded.

\paragraph{Paired position comparison.} For each RoNIN split and baseline $B$, pair sequences by identifier and let $d_j=\mathrm{ATE}_{\mathrm{IB},j}-\mathrm{ATE}_{B,j}$ for the 32 shared test sequences, using the per-sequence position ATE of \autoref{subsec:evaluation_metrics}. Rank the nonzero $|d_j|$ (average tied ranks $R_j$); the Wilcoxon signed-rank statistic is
\begin{equation}\label{eq:paired_wilcoxon}
  W^+=\sum_{j:d_j>0}R_j,\qquad W^-=\sum_{j:d_j<0}R_j.
\end{equation}
The reported $p_{\mathrm{W}}$ is the two-sided Wilcoxon $p$-value for differences symmetric about zero, computed separately for each split and baseline. These comparisons use sequences, not independent training runs; no multiple-comparison adjustment is applied.

\subsubsection{Training Procedure}
\label{sec:appendix_BM}
\begin{algorithm}[H]
    \caption{Augmented conditional bridge matching: one training iteration}
    \label{alg:bridge_matching}
    \begin{algorithmic}[1]
        \STATE \textbf{Input:} paired windows $(x_0,x_1)\sim q$ with $x_0\in[\tilde{\vec{a}},\tilde{\vec{\omega}}]$ and $x_1\in[\vec{v},\vec{\omega}]$; boundary rate $\rho$; frozen pretrained VAE encoder $E_\phi$; EMA decay $\beta$.
        \STATE \textbf{Initialize:} drift network $v_\theta$, log-variances $\sigma=\{\sigma_{s,k}\}$ of \autoref{eq:l_total}, EMA weights $\bar{\theta}\leftarrow\theta$.
        \FOR{each training iteration}
        \STATE Sample a minibatch $(x_0,x_1)\sim q$ and rotate $x_0$ and $x_1$ by the same random planar (XY) rotation.
        \STATE $z_c\leftarrow E_\phi(x_0)$ \hfill\COMMENT{posterior mean, no gradient}
        \STATE Sample $t\sim\mathcal{U}[0,1]$ and set $t\leftarrow0$ with probability $\rho$ \hfill\COMMENT{$t\sim\pi_\rho$}
        \STATE $x_t\leftarrow(1-t)\,x_0+t\,x_1$
        \STATE $\hat{x}_1^{\theta}\leftarrow x_t+(1-t)\,v_\theta\big([x_t;x_0],t,z_c\big)$ \hfill\COMMENT{$[\cdot;\cdot]$: channel concatenation}
        \STATE Take a gradient step on $(\theta,\sigma)$ to decrease $\mathcal{L}_{\text{total}}\big(\hat{x}_1^{\theta},x_1\big)$ \hfill\COMMENT{\autoref{eq:cbm_loss}, \autoref{eq:l_total}}
        \STATE $\bar{\theta}\leftarrow\beta\,\bar{\theta}+(1-\beta)\,\theta$
        \ENDFOR
        \STATE \textbf{Output:} EMA weights $\bar{\theta}$, deployed through \autoref{eq:inference}: $\hat{x}_1=x_0+v_{\bar{\theta}}\big([x_0;x_0],0,z_c\big)$.
    \end{algorithmic}
\end{algorithm}

\autoref{alg:bridge_matching} lists one training iteration. Each iteration draws paired windows, places them on the straight bridge at $t\sim\pi_\rho$, and regresses the terminal state implied by the drift onto $x_1$ (\autoref{eq:cbm_loss}). The VAE encoder is frozen and supplies its posterior mean, so the conditioning is deterministic. The log-variances in \autoref{eq:l_total} are optimized jointly with $\theta$, and validation and testing use the EMA weights.

\subsubsection{Loss Implementation}
\label{app:loss}
Each $\ell_1$ term in \autoref{eq:l_terms} is implemented as a Huber loss on residuals rescaled by $1/\kappa$ with threshold $\delta=\kappa$, where $\kappa=10^{-3}$ for $\vec{v}$ and $\kappa=10^{-3}\pi/180$ for $\vec{\omega}$. Since $H_\kappa(r/\kappa)=r^2/(2\kappa^2)$ for $|r|\le\kappa^2$ and $H_\kappa(r/\kappa)=|r|-\kappa^2/2$ otherwise, the loss is quadratic only for residuals below $\kappa^2$ and otherwise equals the $\ell_1$ residual up to an additive constant; the cosine term is passed through the same function with $\kappa=10^{-3}$. Constant factors do not change the minimizer in $\theta$: multiplying $\mathcal{L}^s_k$ by $c>0$ shifts the optimal $\sigma_{s,k}$ by $\log c$ and leaves the remaining objective unchanged up to a constant. The window sum is therefore computed without the factor $\Delta t$ that would convert it into an integrated displacement or rotation. The cosine in $\mathcal{L}^s_{\text{sim}}$ is taken between the length-$N$ time series of each axis, so it is invariant to the scale of that axis and complements the two $\ell_1$ terms. \revised{At the seed-$997$ checkpoint the learned log-variances are, in rows $(\vec v,\vec\omega)$ and columns $(\mathrm{loc},\mathrm{sim},\mathrm{glob})$, $\sigma_{\vec v}=(-3.13,-1.93,1.00)$ and $\sigma_{\vec\omega}=(-1.27,-1.00,2.08)$, i.e.\ the optimizer weights the two local terms far above the global term for both quantities.}
Explicitly, with $r^s_{c,i}=P^s_{c,i}-G^s_{c,i}$ and $H_\delta(u)=\tfrac12u^2$ for $|u|\le\delta$ and $\delta(|u|-\delta/2)$ otherwise, the implemented terms replacing those in \autoref{eq:l_terms} are
\begin{align}\label{eq:loss_implementation}
  \widetilde{\mathcal L}_{\mathrm{loc}}^s&=\frac{1}{3N}\sum_{c,i}H_{\kappa_s}(r^s_{c,i}/\kappa_s),&
  \widetilde{\mathcal L}_{\mathrm{glob}}^s&=\frac{1}{3}\sum_c H_{\kappa_s}\!\left(\sum_i r^s_{c,i}/\kappa_s\right),\nonumber\\
  \widetilde{\mathcal L}_{\mathrm{sim}}^s&=H_{10^{-3}}\!\left(\overline{\mathcal L}_{\mathrm{sim}}^s/10^{-3}\right),&
  \Psi_{\mathrm{impl}}&=\sum_{s,k}\left[e^{-\sigma_{s,k}}\widetilde{\mathcal L}_{k}^s+\sigma_{s,k}\right].
\end{align}
Here $s\in\{\vec v,\vec\omega\}$ and $k\in\{\mathrm{loc},\mathrm{glob},\mathrm{sim}\}$; $\overline{\mathcal L}_{\mathrm{sim}}^s$ is the batch mean of the per-window cosine discrepancy in \autoref{eq:l_terms}. Local and global terms are batch-averaged after Huber, while the cosine term is batch-averaged before it. Training minimizes the expectation of this batch-level objective over sampled minibatches and bridge times. The population propositions analyze the per-example objective in \autoref{eq:cbm_loss}; the implemented cosine term introduces batch coupling through its aggregation before the nonlinear Huber transform.

\subsubsection{Evaluation Metrics}
\label{subsec:evaluation_metrics}
To assess trajectory fidelity, we employ Absolute Trajectory Error (ATE) and Relative Trajectory Error (RTE)~\citep{6385773}, which are widely adopted in recent literature~\citep{herath2020ronin,liu2020tlio,rao2022ctin,teng2025diffusionimu}. Furthermore, we introduce Trajectory Length Ratio (TLR) and Mean Cosine Similarity (MCS) to quantify scale drift and fine-grained structural consistency, respectively. Let $\mathbf{P} = \{\vec{P}_i\}_{i=1}^N$ and $\mathbf{G} = \{\vec{G}_i\}_{i=1}^N$ denote the predicted and ground-truth position vectors at time step $i$, with step-wise displacements defined as $\Delta \vec{P}_i = \vec{P}_{i+1} - \vec{P}_i$ and $\Delta \vec{G}_i = \vec{G}_{i+1} - \vec{G}_i$.

\begin{description}[leftmargin=*, style=nextline]
    \item[Absolute Trajectory Error (ATE):] Evaluates global consistency by the root-mean-square error between predicted and ground-truth positions, both integrated from the same origin without further alignment and averaged over the three axes, i.e.\ a per-axis RMSE that is $1/\sqrt3$ of the Euclidean-norm ATE; the same evaluator is used for every method:
          \begin{equation}
              \text{ATE} = \sqrt{\frac{1}{3N} \sum_{i=1}^{N} \left\| \vec{P}_i - \vec{G}_i \right\|_2^2}
          \end{equation}

    \item[Relative Trajectory Error (RTE$_{\Delta}$):] Measures local drift by comparing relative displacements over a horizon $\Delta$, capturing the accumulation of error over shorter intervals. The evaluator sets $\Delta=\min(60\cdot f_s,\,N-1)$, i.e.\ a 60-second window at the sequence sampling rate $f_s$ (the full trajectory when shorter than 60\,s):
          \begin{equation}
              \text{RTE}_{\Delta} = \sqrt{\frac{1}{3(N-\Delta)} \sum_{i=1}^{N-\Delta} \left\| (\vec{P}_{i+\Delta} - \vec{P}_i) - (\vec{G}_{i+\Delta} - \vec{G}_i) \right\|_2^2}
          \end{equation}

    \item[Trajectory Length Ratio (TLR):] Measures macroscopic scale drift by comparing instantaneous path lengths:
          \begin{equation}
              \text{TLR} = \frac{\sum_{i=1}^{N-1} \left\| \Delta \vec{P}_i \right\|_2}{\sum_{i=1}^{N-1} \left\| \Delta \vec{G}_i \right\|_2}
          \end{equation}
          A value of $\text{TLR} = 1$ signifies perfect length matching, while $\text{TLR} < 1$ and $\text{TLR} > 1$ indicate path underestimation and overestimation (due to noise), respectively. Because ATE and RTE can be artificially minimized by models that conservatively under-predict movement on bounded or closed-loop trajectories, TLR serves as a critical counterbalance to penalize scale collapse.

    \item[Mean Cosine Similarity (MCS):] Assesses frame-by-frame directional alignment by averaging the cosine of the angle between corresponding displacement vectors; it is reported only for dense methods, since window-level methods produce one displacement per window:
          \begin{equation}
              \text{MCS} = \frac{1}{N-1} \sum_{i=1}^{N-1} \frac{\Delta \vec{P}_i^\top \Delta \vec{G}_i}{\max\big(\| \Delta \vec{P}_i \|_2,\epsilon\big)\,\max\big(\| \Delta \vec{G}_i \|_2,\epsilon\big)}
          \end{equation}
          where $\epsilon=10^{-8}$ keeps zero-length steps defined (they contribute $0$) and $\text{MCS} \in [-1, 1]$. While ATE evaluates macroscopic drift, MCS is used as a proxy for frame-level directional consistency. It does not by itself establish recovery of raw sensor dynamics or signal denoising.
\end{description}
For orientation, the predicted angular rate is integrated on $SO(3)$ and converted to Euler angles; orientation ATE and RTE apply the same formulas to the Euler-angle sequences, with angles wrapped to $[-\pi,\pi]$ for RTE, and orientation TLR compares the accumulated angle lengths.

\subsubsection{Statistical Reporting Conventions}
\label{app:stat_protocol}
All comparisons in this paper are exploratory: paired two-sided Wilcoxon signed-rank tests on per-sequence values averaged over seeds, with no multiplicity adjustment, and no equivalence test is run; "no detected difference" is therefore not a claim of equivalence. Seed lists and resampling units are stated per table. A confirmatory protocol -- Holm-corrected hypothesis families with rank-biserial effect sizes, subject-clustered bootstrap confidence intervals ($10^4$ resamples over subjects), exact permutation tests over seeds, and TOST equivalence at a pre-specified margin -- is specified here for the additional baseline/seed runs that remain pending; until those runs exist, no claim in this paper is confirmatory. Per-channel bridge scales are loader normalization constants applied identically to source, target, loss and evaluation; they are not tuned per experiment.

\subsubsection{Dataset Analysis}
\label{subsec:datasets}

\begin{table*}[htbp]
    \centering
    \caption{\textbf{Hybrid dataset composition and splits.} Sequences and samples per split, with the motion type (planar 2D or full 3D) and the ground-truth source. Datasets: OxIOD~\citep{chen2018oxiod}, RIDI~\citep{yan2018ridi}, RoNIN~\citep{herath2020ronin}, and TLIO~\citep{liu2020tlio}.}
    \label{tab:dataset_dist}
    \scriptsize
    \compacttabular{9}{llc rr rr rr}{%
        \toprule
        \multirow{2}{*}{\textbf{Dataset}} & \multirow{2}{*}{\textbf{Annotation}} & \multirow{2}{*}{\textbf{Motion}} & \multicolumn{2}{c}{\textbf{Train}} & \multicolumn{2}{c}{\textbf{Val}} & \multicolumn{2}{c}{\textbf{Test}} \\
        \cmidrule(lr){4-5} \cmidrule(lr){6-7} \cmidrule(l){8-9}
        & & & \textbf{Seq.} & \textbf{Samples} & \textbf{Seq.} & \textbf{Samples} & \textbf{Seq.} & \textbf{Samples} \\
        \midrule
        OxIOD (V) & VICON  & 2D & 112 & 124,015 & 20 & 20,555 & 4  & 584    \\
        OxIOD (T) & Tango  & 2D & 26  & 12,173  & 2  & 732    & 2  & 303    \\
        RIDI      & Tango  & 2D & 66  & 39,586  & 10 & 5,966  & 18 & 2,172  \\
        RoNIN-S   & ARCore & 2D & 72  & 240,895 & 16 & 49,365 & 32 & 17,713 \\
        RoNIN-U   & ARCore & 2D & --  & --      & -- & --     & 32 & 18,217 \\
        TLIO      & MSCKF  & 3D & 283 & 550,063 & 35 & 67,998 & 36 & 11,379 \\
        \midrule
        \textbf{Total} & -- & -- & \textbf{697} & \textbf{966,732} & \textbf{105} & \textbf{144,616} & \textbf{130} & \textbf{50,368} \\
        \bottomrule
    }
\end{table*}
The composition of the hybrid dataset for InertialBridge is summarized in \autoref{tab:dataset_dist}. We categorize the sequences by motion type: while OxIOD, RIDI, and RoNIN focus on planar pedestrian movement (2D), the TLIO dataset introduces more complex 3D trajectories. As shown in \autoref{tab:position_metrics}, the different motion profiles and ground-truth sources may contribute to estimation variance.

The frame transform follows dataset-specific conventions rather than a single universal body- or world-frame convention. The RIDI and RoNIN loaders rotate sensor vectors with calibrated quaternions, OxIOD relies on its sensor-to-world rotation, and TLIO consumes stored preprocessed arrays directly. The orientation source is dataset- and mode-dependent, and we audit it here because it bounds what the comparisons may claim: in RoNIN the test mode rotates the sensor vectors with the device game-rotation vector only (the loader requests device orientation exclusively at test time), so the headline RoNIN seen/unseen comparisons use device-estimated, causally available orientation rather than reference orientation; training and validation may additionally select a reference orientation when the device estimate deviates beyond a stated threshold. RIDI likewise uses the game rotation vector, aligned to a constant initial Tango heading. OxIOD inputs are rotated with the reference VIO orientation and TLIO consumes stored reference-rotated arrays; because every method in our tables is trained and evaluated under the same loader convention, these choices are protocol-consistent across methods, but an on-device deployment on OxIOD- or TLIO-style data would need a device-orientation source, and we list this as a deployment caveat rather than a benchmark advantage. The acceleration signal retains gravity rather than undergoing a universal gravity-removal step, and step-based segmentation and auxiliary rotation-noise augmentation are disabled. These distinctions must be respected in any metric recomputation or cross-dataset comparison.

\subsubsection{Inference Solver Analysis}
\label{subsec:Solver}
\begin{figure*}[htbp]
    \centering
    \begin{minipage}[t]{0.245\linewidth}
        \centering
        \includegraphics[width=\linewidth]{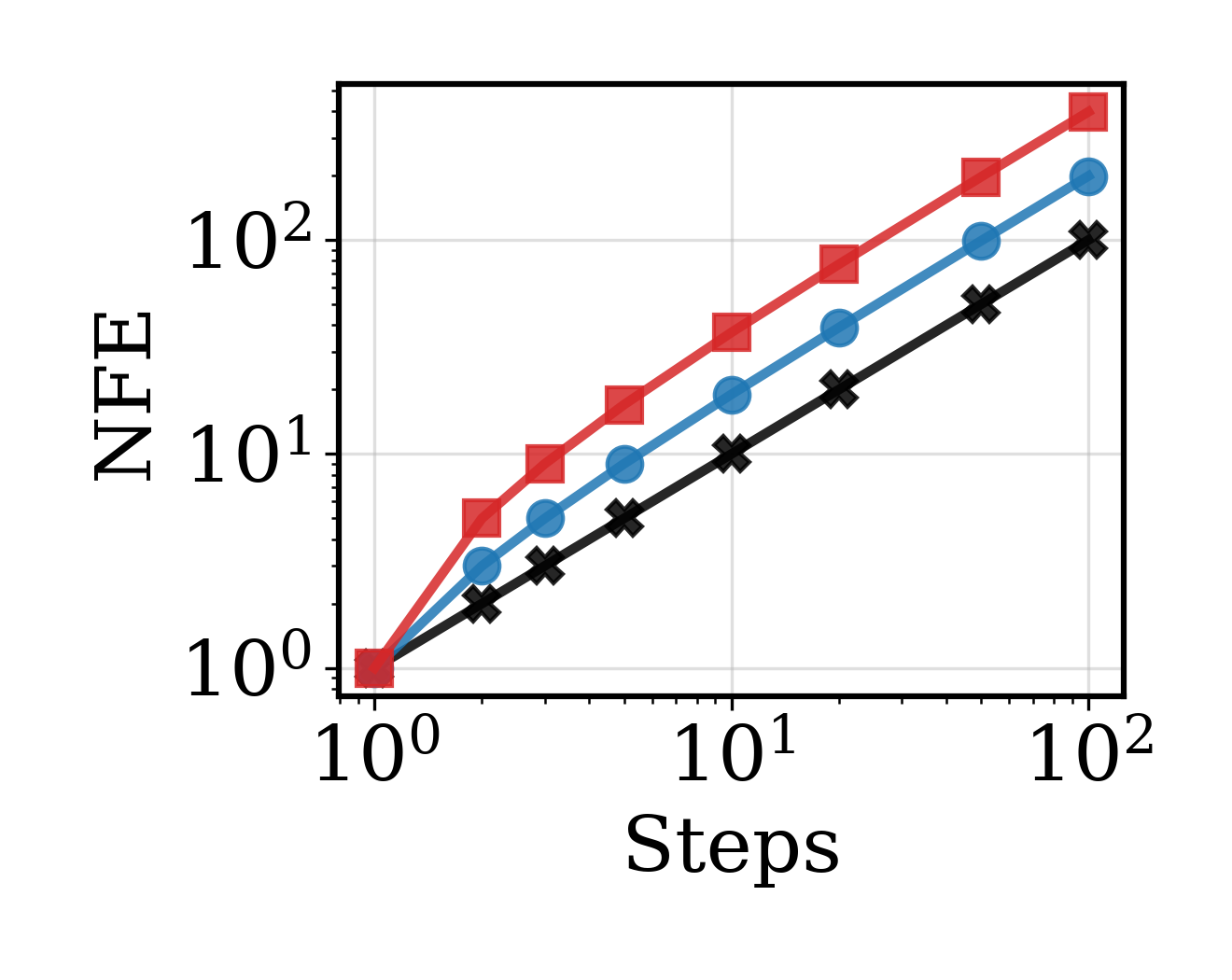}
    \end{minipage}
    \begin{minipage}[t]{0.245\linewidth}
        \centering
        \includegraphics[width=\linewidth]{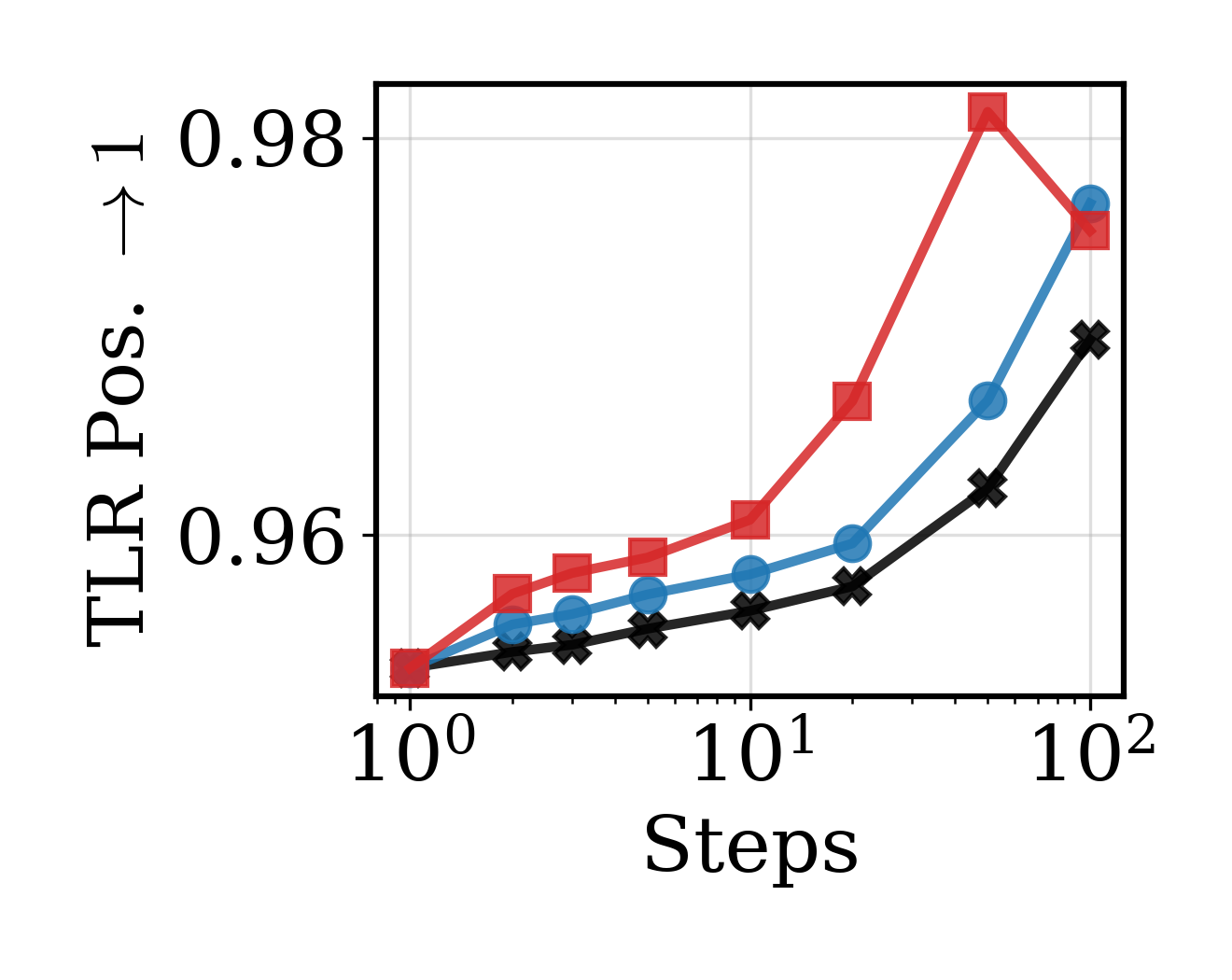}
    \end{minipage}
    \begin{minipage}[t]{0.245\linewidth}
        \centering
        \includegraphics[width=\linewidth]{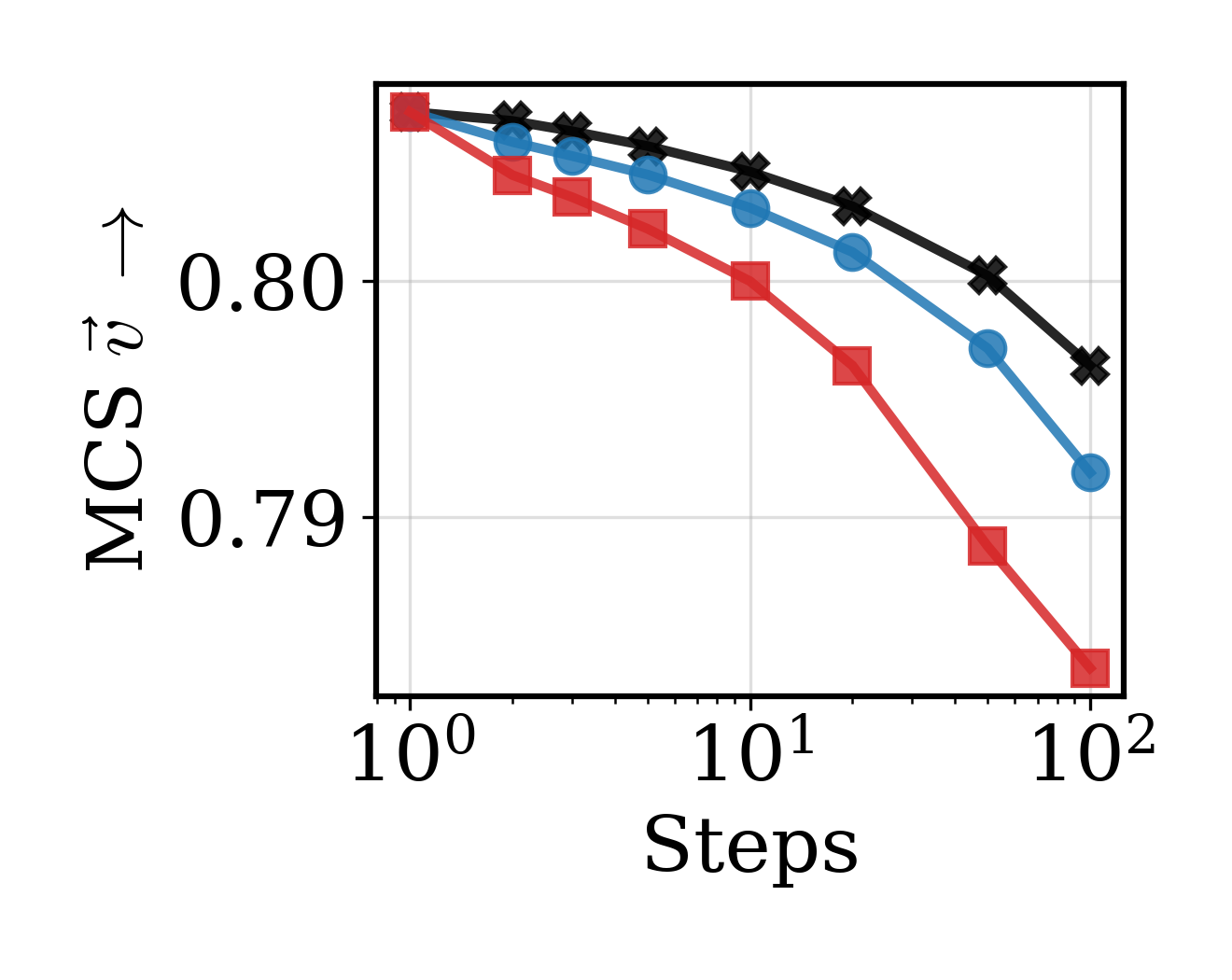}
    \end{minipage}
    \begin{minipage}[t]{0.245\linewidth}
        \centering
        \includegraphics[width=\linewidth]{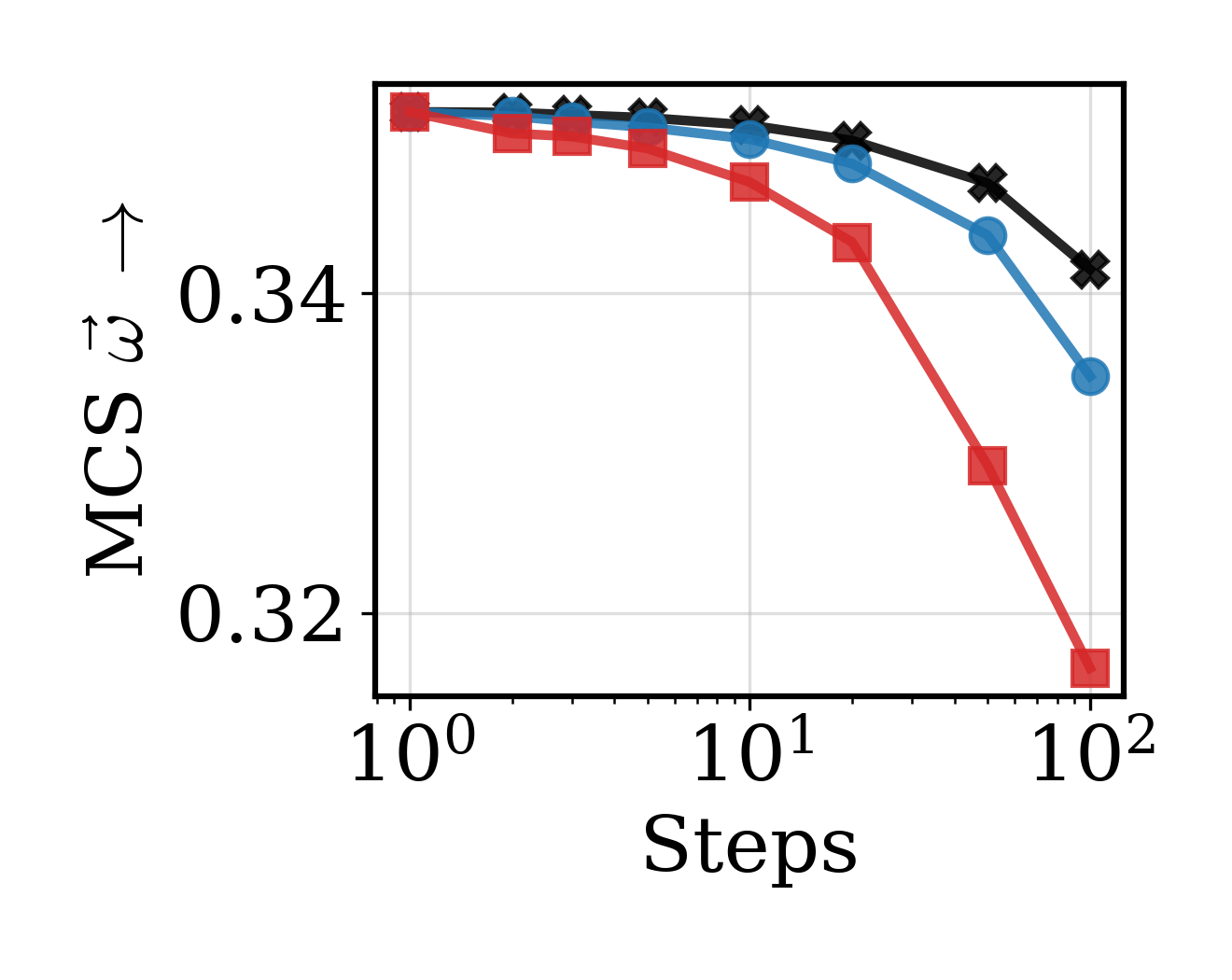}
    \end{minipage}
    \\
    \begin{minipage}[t]{0.245\linewidth}
        \centering
        \includegraphics[width=\linewidth]{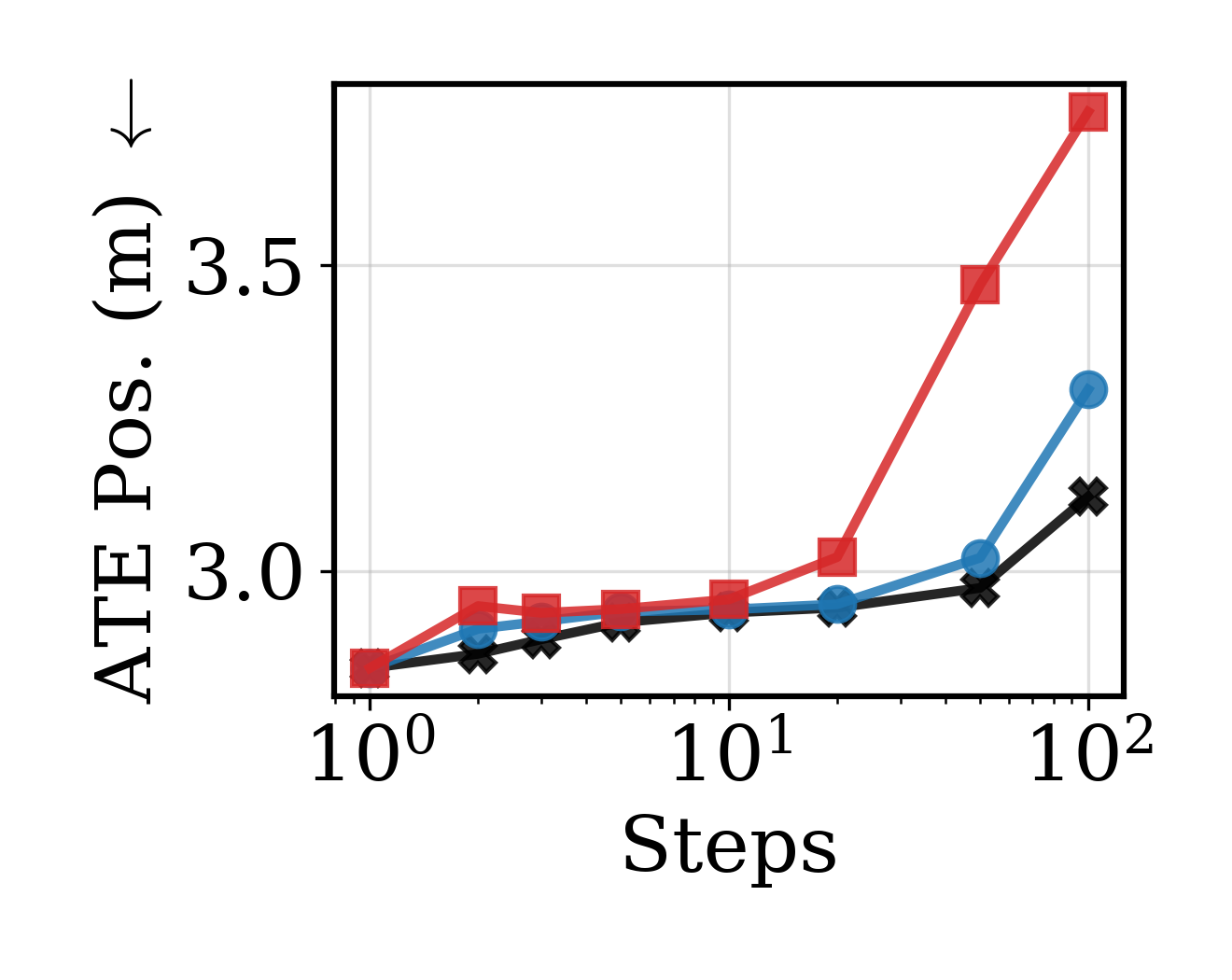}
    \end{minipage}
    \begin{minipage}[t]{0.245\linewidth}
        \centering
        \includegraphics[width=\linewidth]{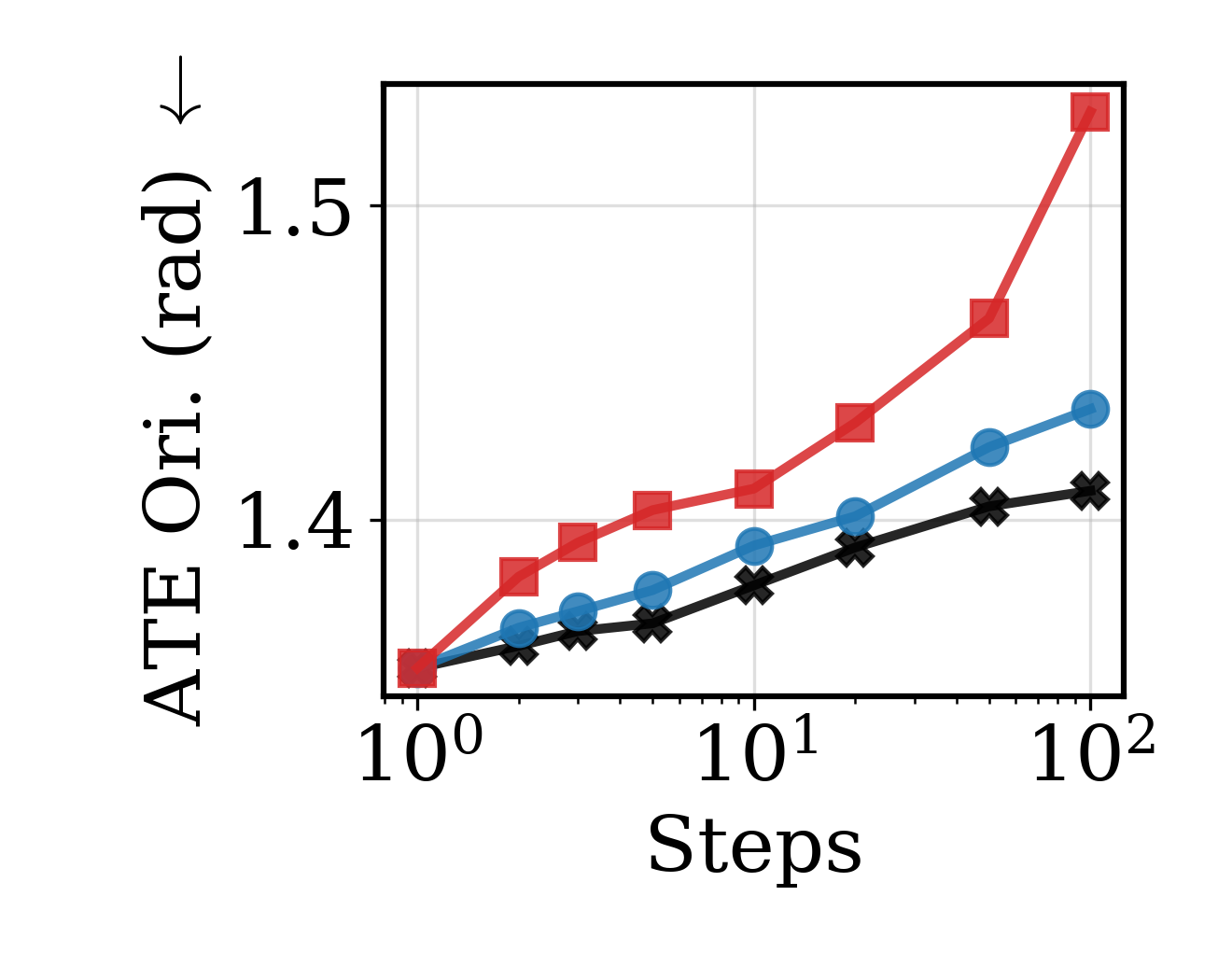}
    \end{minipage}
    \begin{minipage}[t]{0.245\linewidth}
        \centering
        \includegraphics[width=\linewidth]{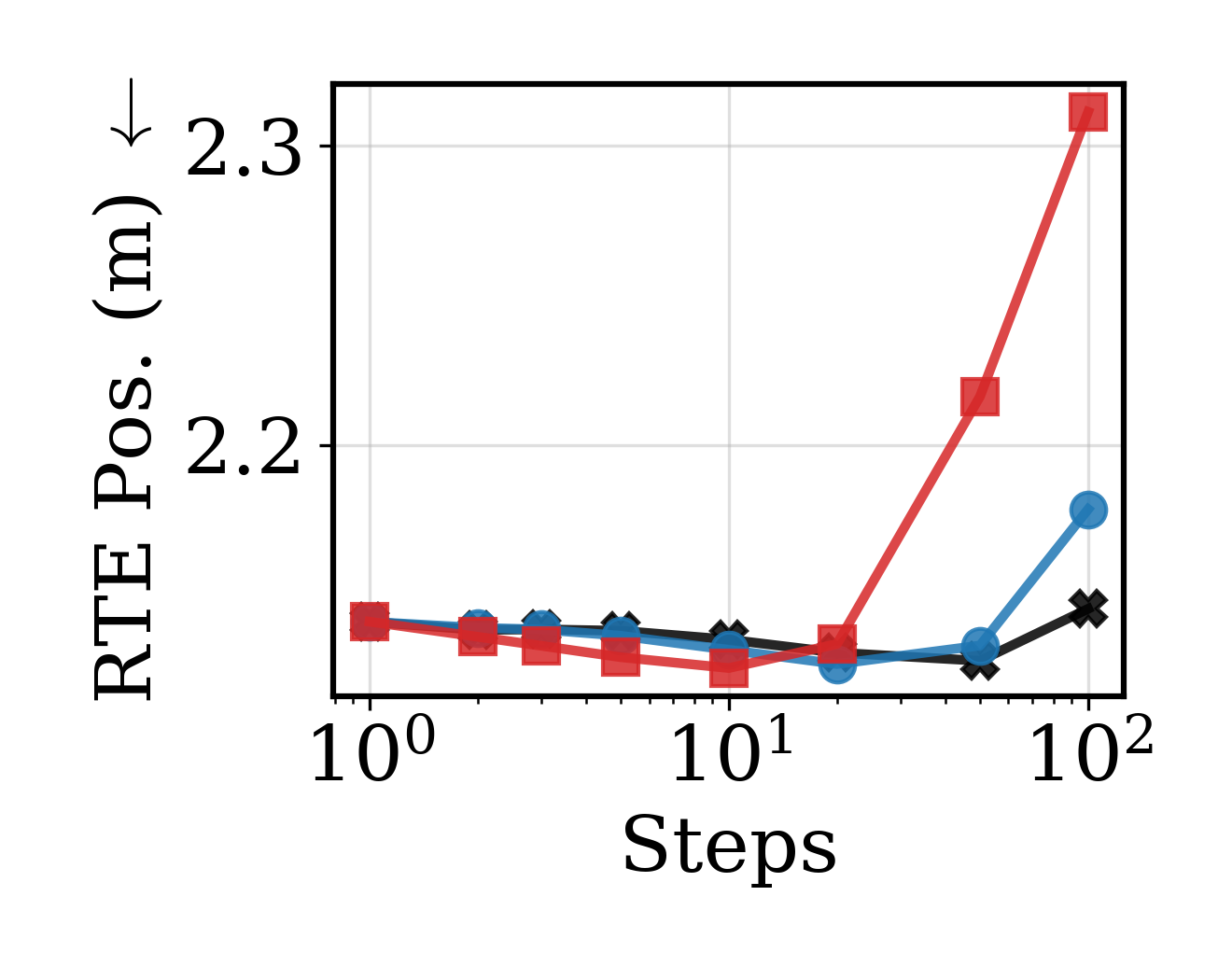}
    \end{minipage}
    \begin{minipage}[t]{0.245\linewidth}
        \centering
        \includegraphics[width=\linewidth]{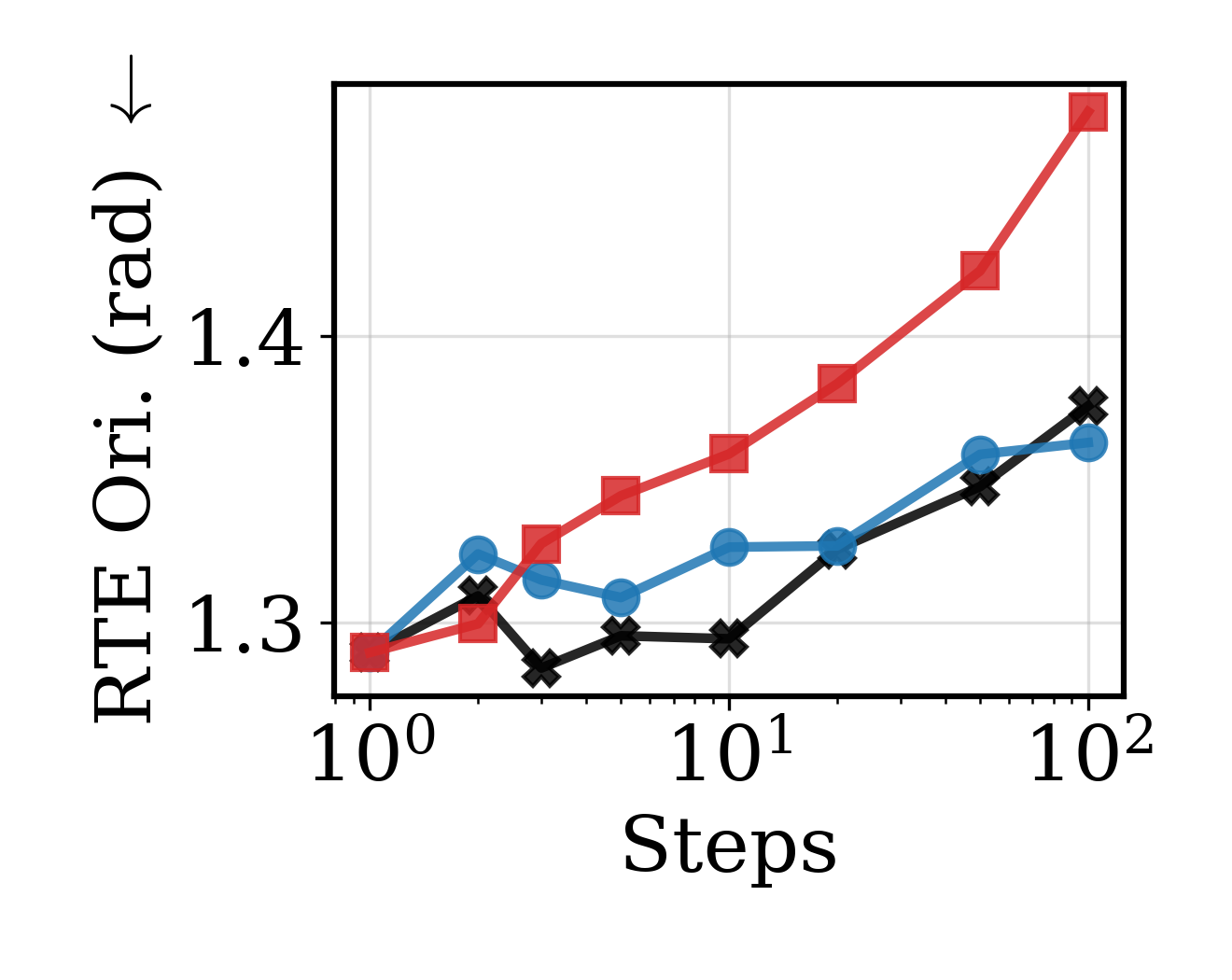}
    \end{minipage}
    \\
    \includegraphics[width=0.4\linewidth]{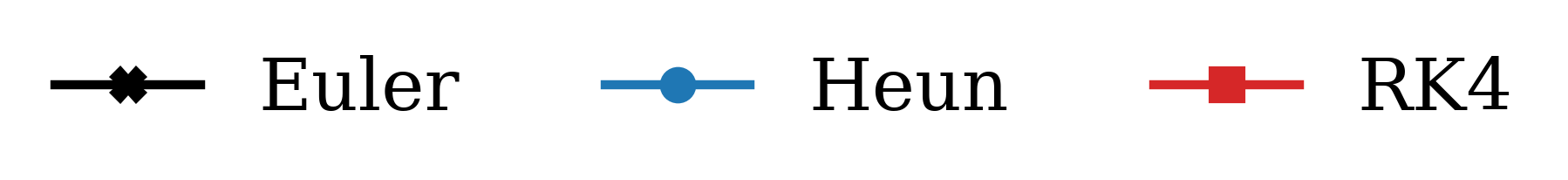}
    \caption{\textbf{Solver and step-count sweep} of the pooled IB model of \autoref{tab:position_metrics}, aggregated over all test sequences (inference only, same checkpoint). NFE is the number of network evaluations; the cost of one evaluation is given in \autoref{tab:baseline_position_error}. With one step the three solvers coincide and reproduce \autoref{tab:position_metrics}.}
    \label{fig:inference_comparison}
\end{figure*}


We conduct a timestep ablation using the kinematic metrics ATE, RTE, and MCS; image-generation inference schedules are not assumed to transfer to this task.

We evaluate three numerical integration schemes for Bridge Matching inference: the first-order Euler method~\citep{lipman2023flow}, the second-order Heun method~\citep{karras2022elucidating}, and the fourth-order Runge-Kutta (RK4)~\citep{songscore}. All three solvers take their last step as an Euler step, so a sweep with $T$ steps from $1$ to $1000$ with evaluations for Euler, Heun, and RK4, respectively (\autoref{fig:inference_comparison}); the cost therefore grows linearly with $T$.

With one step, the three solvers coincide at an aggregate position ATE of $2.84$\,m. Additional steps increase ATE for every solver, to $3.12$, $3.30$, and $3.75$\,m at $T=100$ for Euler, Heun, and RK4, and lower the MCS of $\vec{v}$ and $\vec{\omega}$; RTE changes by at most $0.02$\,m for $T\le20$. This matches consequence (i) of \autoref{sec:method_justification}: at the optimum all solvers return the same prediction, and additional steps expose the approximation error of the learned interior field. We therefore use the Euler method with a single step ($T=1$). Boundary-sampling sensitivity is analyzed in \autoref{subsec:boundary_ablation}.

\subsubsection{Inference Analysis by Datasets}
\begin{figure*}[htbp]
    \centering
    \begin{minipage}[t]{0.245\linewidth}
        \centering
        \includegraphics[width=\linewidth]{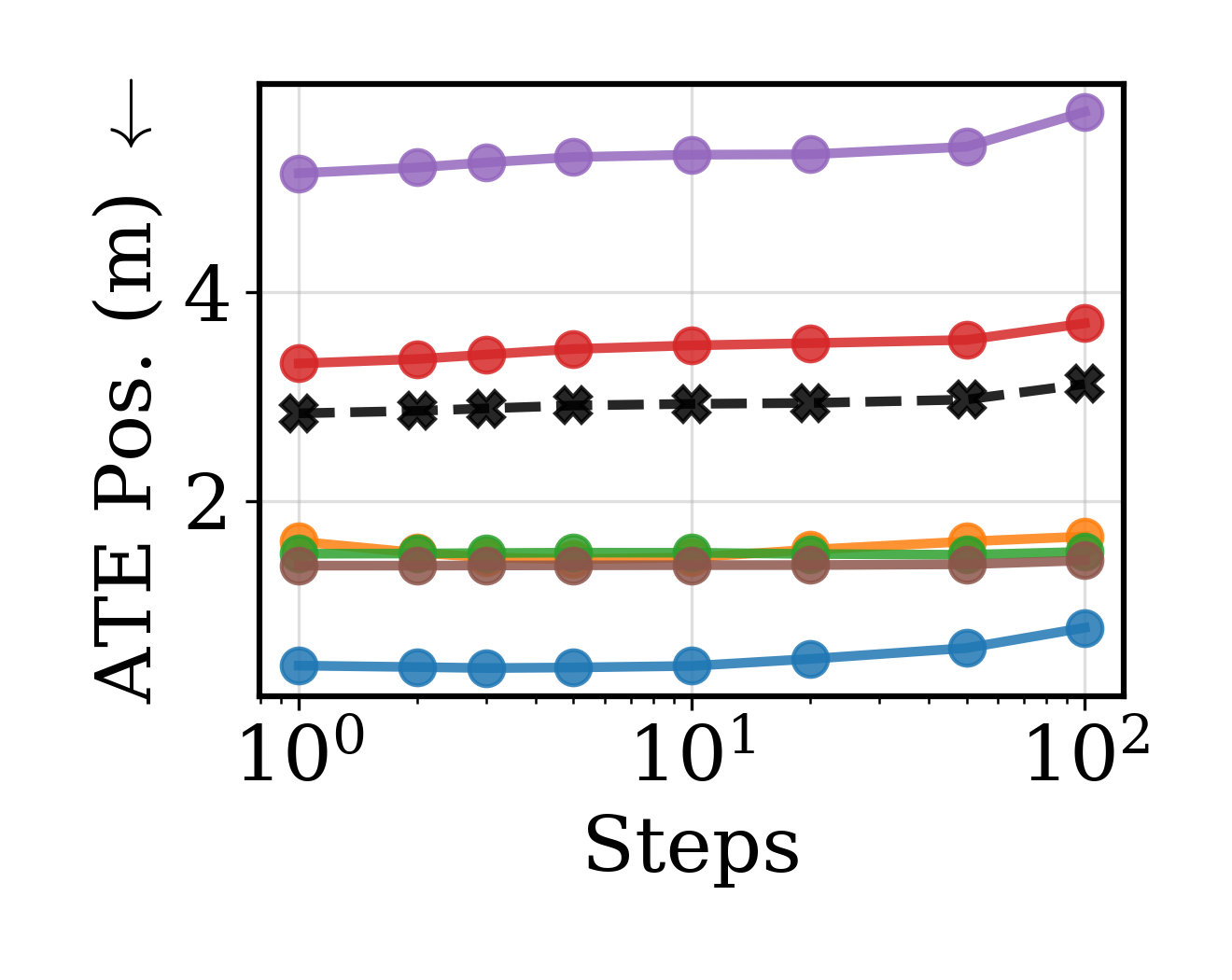}
    \end{minipage}
    \begin{minipage}[t]{0.245\linewidth}
        \centering
        \includegraphics[width=\linewidth]{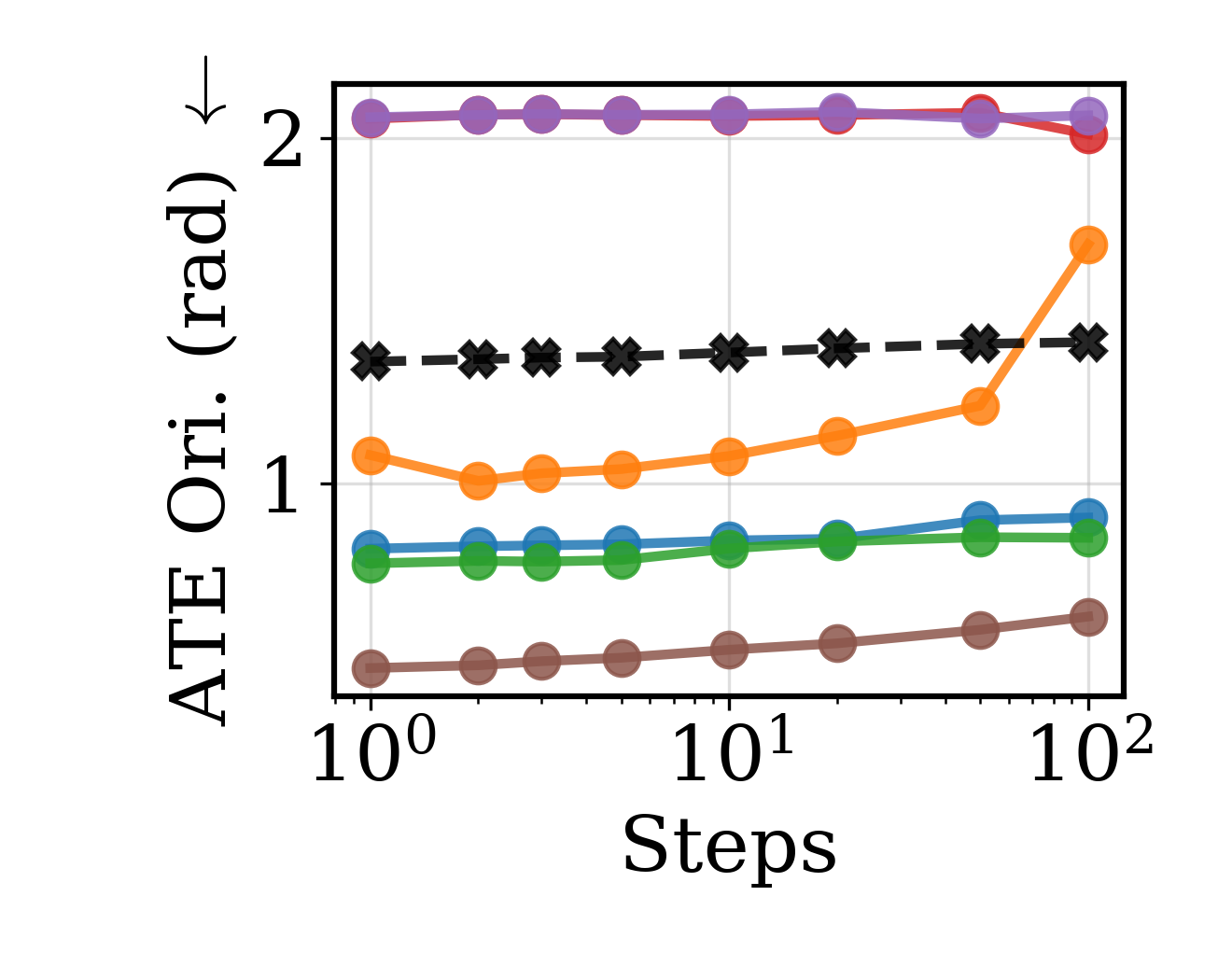}
    \end{minipage}
    \begin{minipage}[t]{0.245\linewidth}
        \centering
        \includegraphics[width=\linewidth]{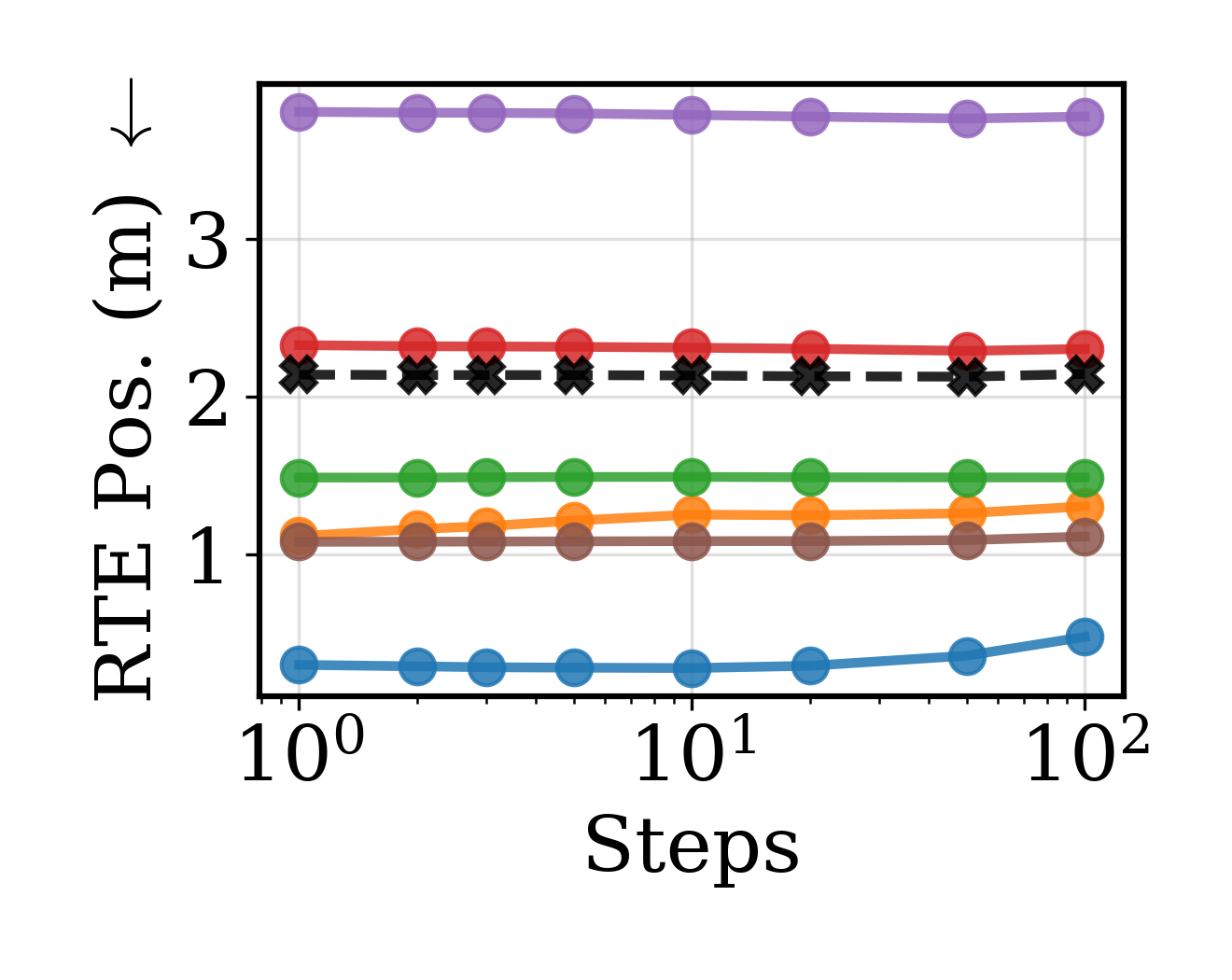}
    \end{minipage}
    \begin{minipage}[t]{0.245\linewidth}
        \centering
        \includegraphics[width=\linewidth]{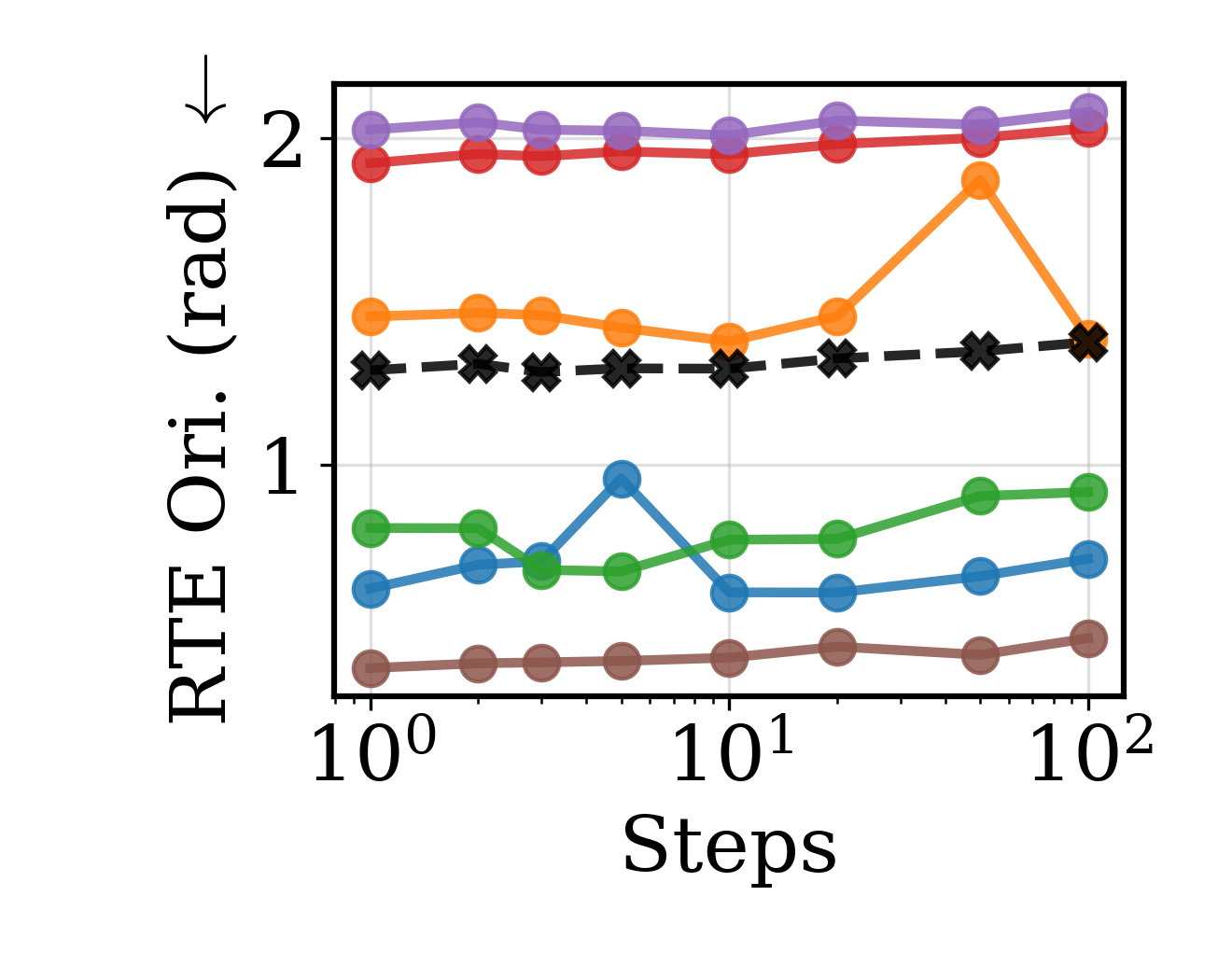}
    \end{minipage}
    \\
    \begin{minipage}[t]{0.245\linewidth}
        \centering
        \includegraphics[width=\linewidth]{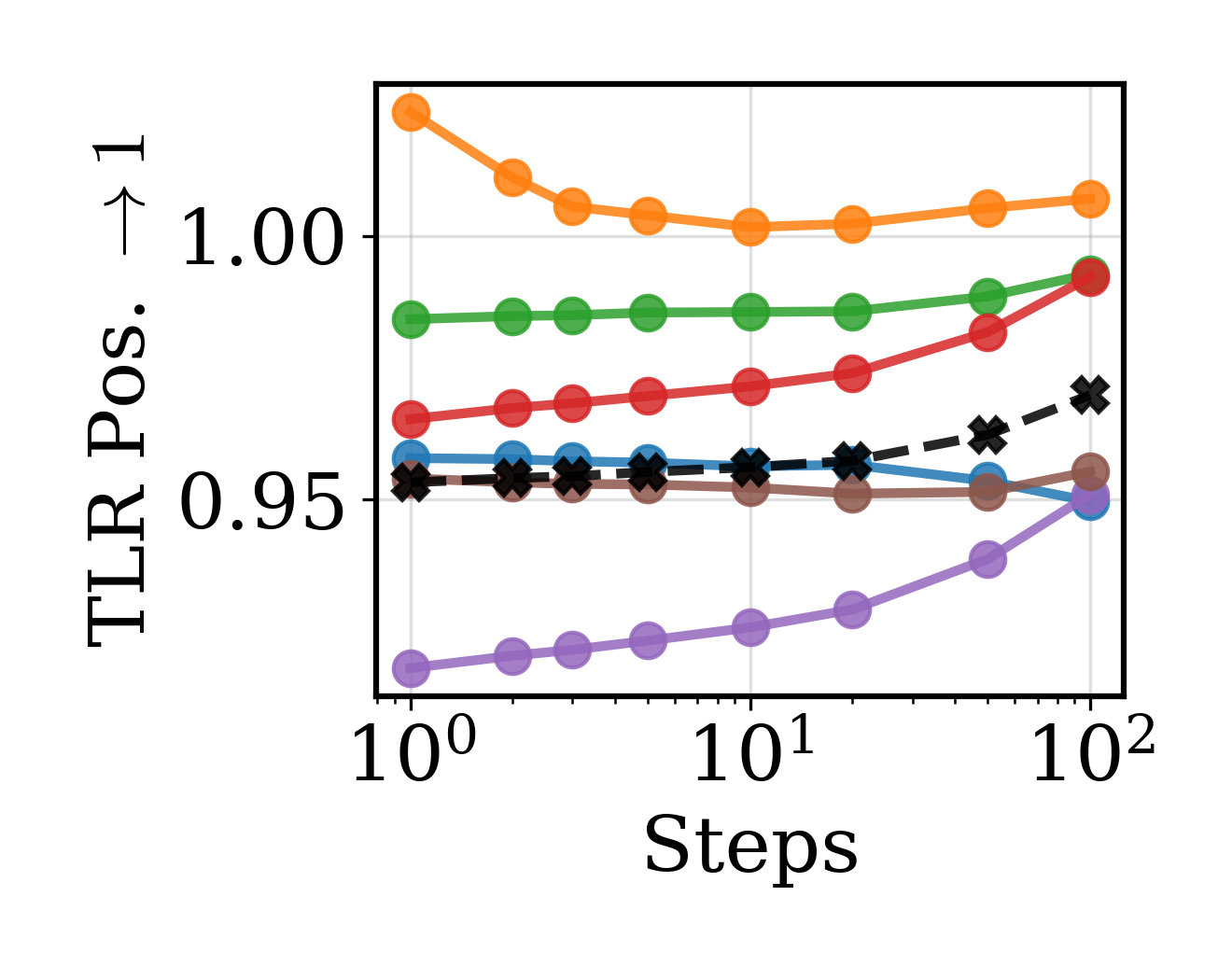}
    \end{minipage}
    \begin{minipage}[t]{0.245\linewidth}
        \centering
        \includegraphics[width=\linewidth]{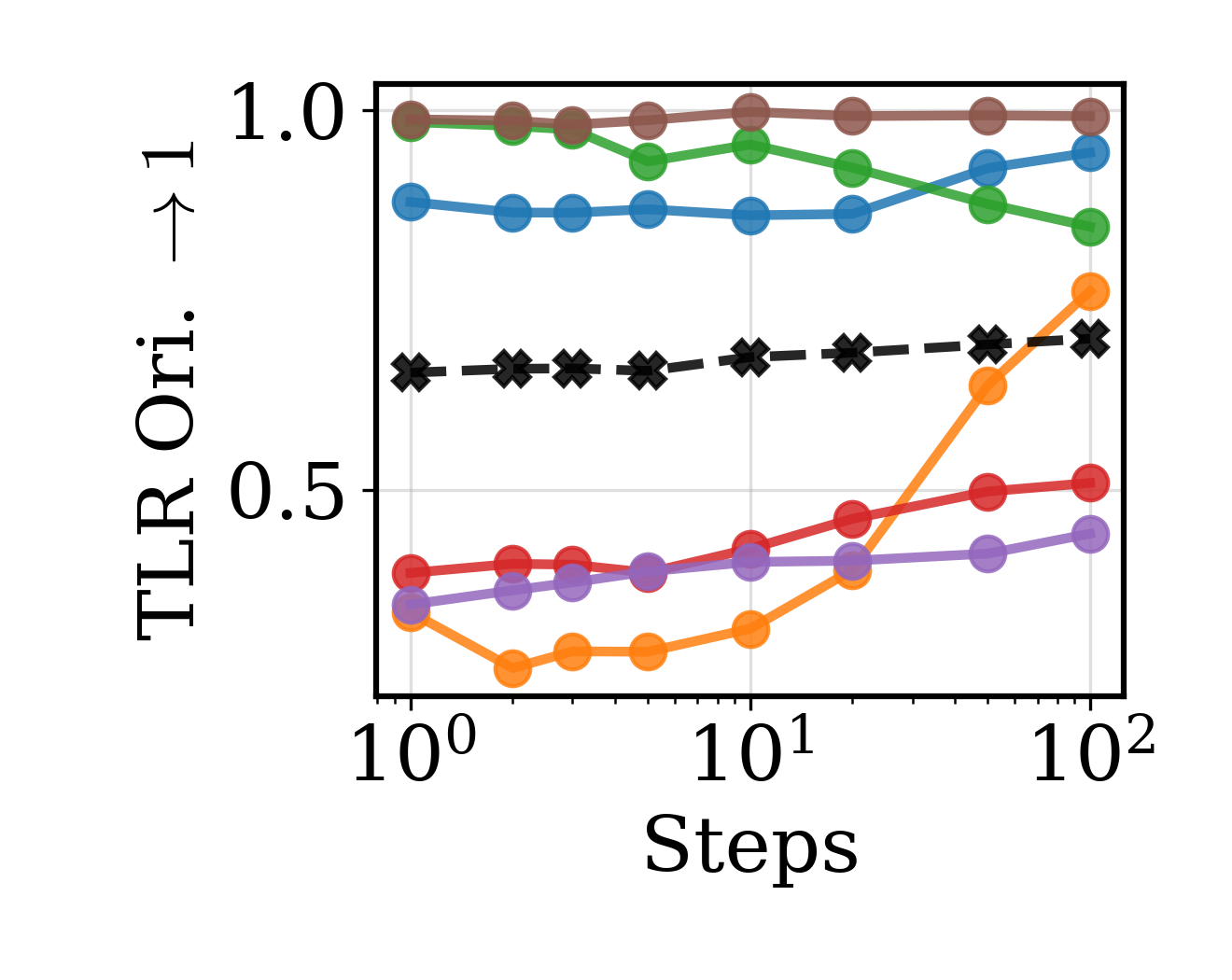}
    \end{minipage}
    \begin{minipage}[t]{0.245\linewidth}
        \centering
        \includegraphics[width=\linewidth]{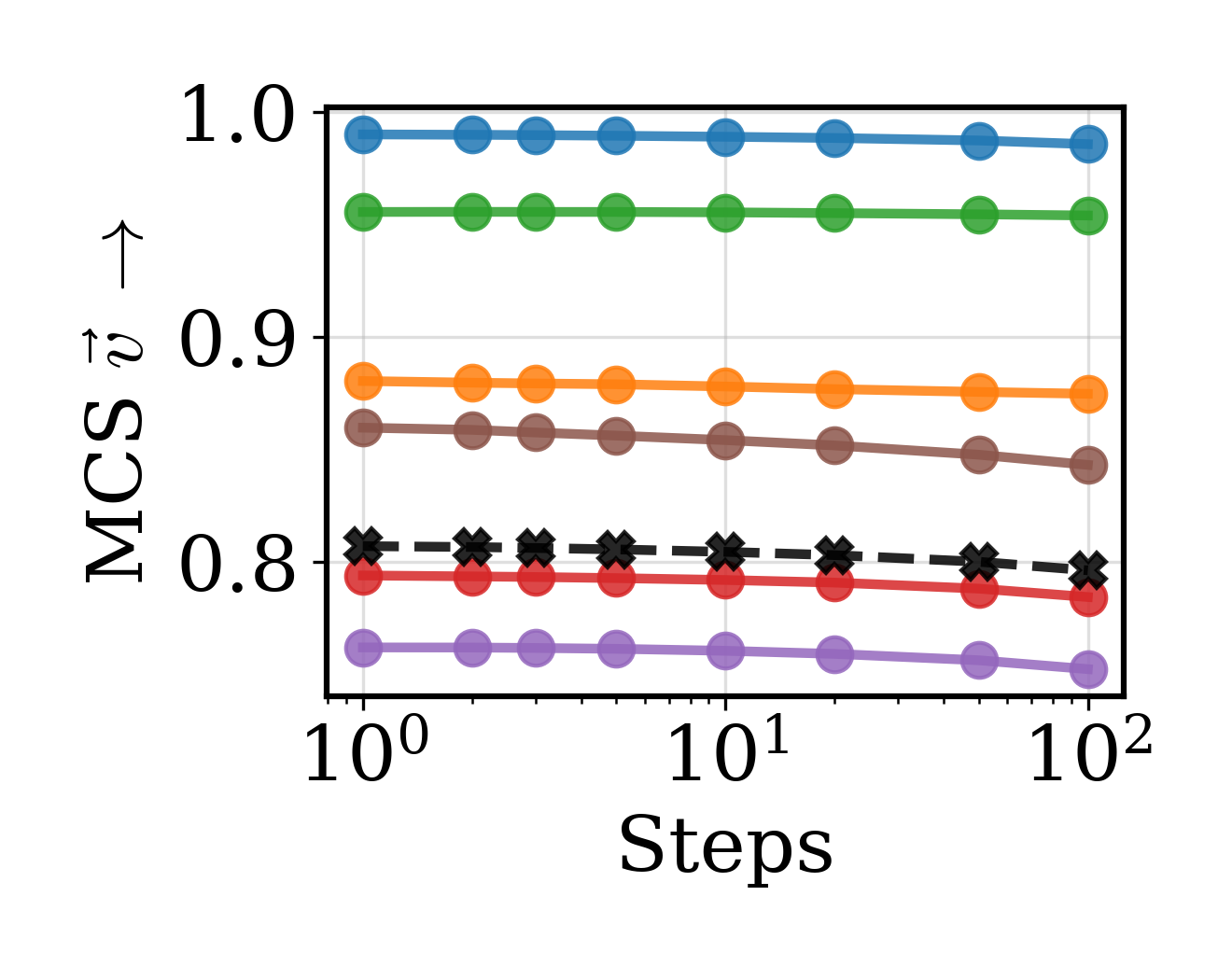}
    \end{minipage}
    \begin{minipage}[t]{0.245\linewidth}
        \centering
        \includegraphics[width=\linewidth]{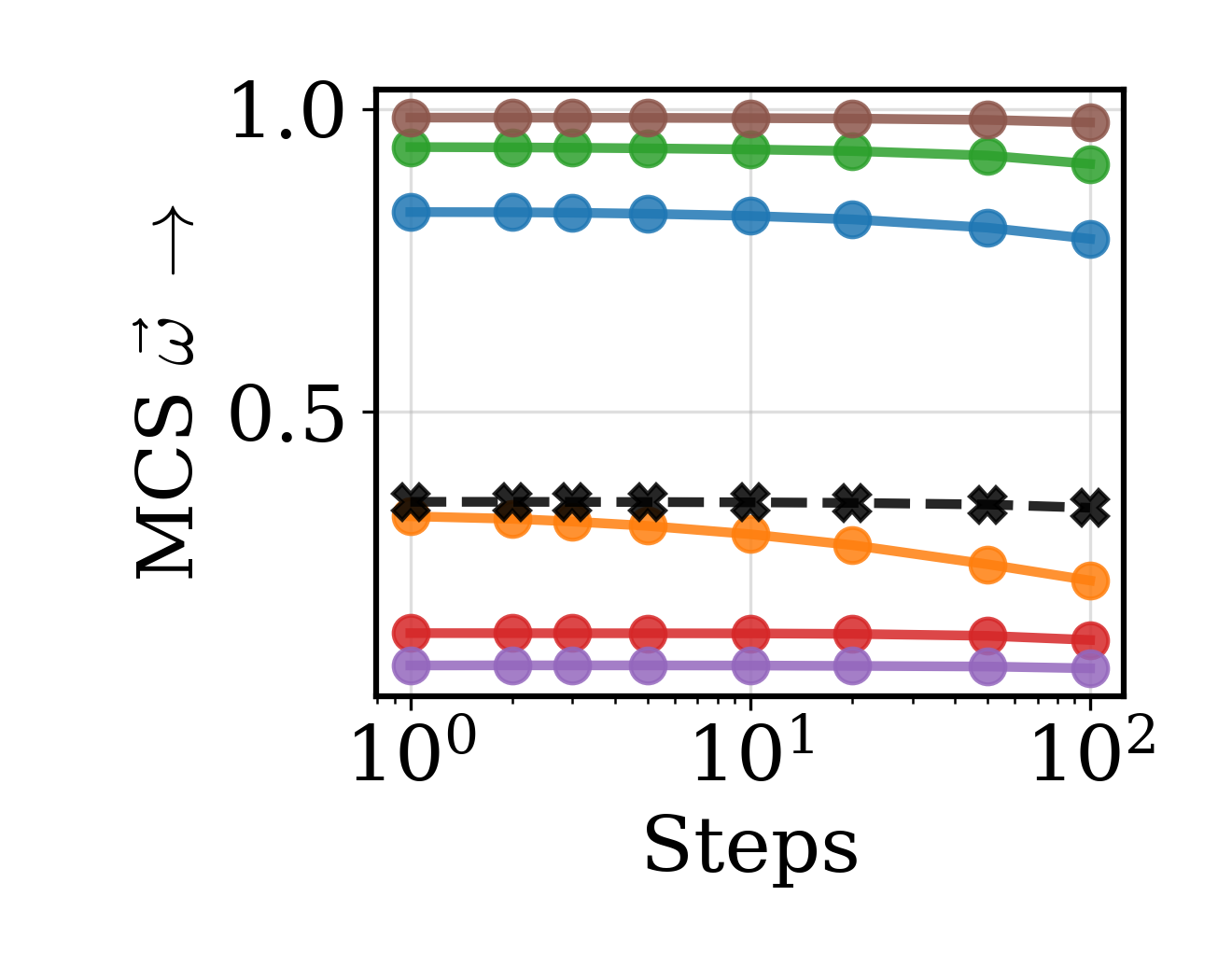}
    \end{minipage}
    \\
    \includegraphics[width=\linewidth]{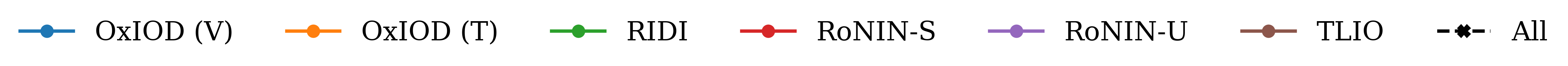}
    \caption{\textbf{Per-dataset sensitivity to the number of Euler steps} for the pooled IB model of \autoref{tab:position_metrics} (inference only, same checkpoint as \autoref{fig:inference_comparison}); ``All'' is the aggregate over all test sequences.}
    \label{fig:inference_comparison_by_datasets}
\end{figure*}
\autoref{fig:inference_comparison_by_datasets} shows how the reported ATE, RTE, TLR, and MCS values change with Euler inference steps across the evaluated datasets. Position ATE at one step equals the entries of \autoref{tab:position_metrics} on every split. One step gives the lowest ATE on RoNIN-S, RoNIN-U, TLIO, and in aggregate; on OxIOD (V), OxIOD (T), and RIDI a few steps lower ATE slightly (to $0.40$, $1.44$, and $1.49$\,m, from $0.42$, $1.61$, and $1.50$\,m), where the OxIOD (T) test split contains two sequences. At $100$ steps ATE is higher than at one step on every split, with the largest increase on RoNIN-U ($5.14$ to $5.73$\,m). We therefore use one-step inference, which Proposition~\ref{prop:onestep} shows is exact at the optimum.

\subsubsection{Comparative Analysis of Baseline Performance across Datasets}
\label{subsusbsec:comparative_analysis}
\begin{table*}[htbp]
    \centering
    \caption{\textbf{Position and orientation performance on the hybrid setting.} All methods are trained on the union of RIDI, RoNIN, OxIOD (VICON and Tango), and TLIO and tested on each split and on RoNIN-U. Entries are mean $\pm$ std over test sequences; best per column and block in \textbf{bold}; -- marks a metric the method does not output. Orientation is reported for IONet and IB, the two methods with an orientation output; orientation ATE and RTE are in radians. Neither method’s integrated orientation on RoNIN is above the chance reference ($1.81$\,rad RMS), so orientation entries there are reported for completeness only and are not a claim. Values use a different protocol from \autoref{tab:baseline_position_error} and should not be compared across tables.}
    \label{tab:position_metrics}
    \scriptsize
    \compacttabular{8}{l ccccccc}{%
        \toprule
        \textbf{Method} & \textbf{OxIOD (V)} & \textbf{OxIOD (T)} & \textbf{RIDI} & \textbf{RoNIN-S} & \textbf{RoNIN-U} & \textbf{TLIO} & \textbf{All} \\
        \midrule
        \multicolumn{8}{@{}l}{\textit{Position ATE (m) $\downarrow$}} \\
        \midrule
        IONet & $0.53{\pm}0.28$ & $1.80{\pm}0.78$ & $1.86{\pm}1.09$ & $4.48{\pm}2.05$ & $5.32{\pm}3.46$ & $1.59{\pm}1.36$ & $3.31{\pm}2.78$ \\
        RoNINResNet & $1.63{\pm}2.01$ & $1.47{\pm}0.47$ & $\mathbf{1.43{\pm}0.79}$ & $3.40{\pm}1.54$ & $4.93{\pm}3.46$ & $\mathbf{1.34{\pm}1.17}$ & $2.82{\pm}2.56$ \\
        RoNINLSTM & $2.57{\pm}3.70$ & $1.80{\pm}0.63$ & $1.80{\pm}0.98$ & $3.90{\pm}1.55$ & $4.94{\pm}2.72$ & $1.66{\pm}1.40$ & $3.14{\pm}2.37$ \\
        RoNINTCN & $1.74{\pm}1.39$ & $3.20{\pm}1.01$ & $1.74{\pm}0.83$ & $4.57{\pm}2.37$ & $6.25{\pm}4.25$ & $1.98{\pm}1.46$ & $3.73{\pm}3.21$ \\
        TLIO & $1.90{\pm}2.18$ & $1.98{\pm}0.57$ & $1.76{\pm}1.00$ & $3.48{\pm}1.72$ & $5.29{\pm}3.92$ & $1.35{\pm}1.23$ & $3.00{\pm}2.82$ \\
        EqNIO (O(2)) & $0.58{\pm}0.35$ & $1.46{\pm}0.60$ & $1.75{\pm}1.39$ & $\mathbf{3.16{\pm}1.46}$ & $\mathbf{4.33{\pm}2.06}$ & $1.39{\pm}1.19$ & $\mathbf{2.63{\pm}1.97}$ \\
        DiffusionIMU & $1.04{\pm}0.92$ & $\mathbf{1.41{\pm}0.08}$ & $2.09{\pm}0.91$ & $3.70{\pm}1.51$ & $5.78{\pm}4.64$ & $1.97{\pm}1.27$ & $3.38{\pm}3.05$ \\
        \textbf{IB (Ours)} & $\mathbf{0.42{\pm}0.10}$ & $1.61{\pm}0.85$ & $1.50{\pm}0.61$ & $3.32{\pm}1.38$ & $5.14{\pm}3.33$ & $1.38{\pm}1.34$ & $2.84{\pm}2.54$ \\
        \midrule
        \multicolumn{8}{@{}l}{\textit{Position RTE (m) $\downarrow$}} \\
        \midrule
        IONet & $0.36{\pm}0.05$ & $1.35{\pm}0.61$ & $1.62{\pm}0.65$ & $2.63{\pm}1.36$ & $4.06{\pm}1.96$ & $1.16{\pm}2.02$ & $2.33{\pm}2.03$ \\
        RoNINResNet & $0.76{\pm}0.77$ & $1.18{\pm}0.23$ & $\mathbf{1.49{\pm}0.70}$ & $\mathbf{2.32{\pm}1.22}$ & $3.67{\pm}1.66$ & $\mathbf{1.06{\pm}1.93}$ & $\mathbf{2.11{\pm}1.83}$ \\
        RoNINLSTM & $1.21{\pm}1.46$ & $1.13{\pm}0.12$ & $1.84{\pm}0.87$ & $2.65{\pm}1.35$ & $4.16{\pm}1.85$ & $1.25{\pm}2.09$ & $2.45{\pm}2.03$ \\
        RoNINTCN & $0.80{\pm}0.35$ & $2.28{\pm}0.33$ & $1.87{\pm}1.03$ & $2.68{\pm}1.38$ & $4.02{\pm}1.93$ & $1.44{\pm}2.04$ & $2.48{\pm}1.97$ \\
        TLIO & $0.86{\pm}0.92$ & $1.41{\pm}0.11$ & $1.70{\pm}0.78$ & $2.38{\pm}1.28$ & $3.86{\pm}1.84$ & $1.09{\pm}1.94$ & $2.23{\pm}1.92$ \\
        EqNIO (O(2)) & $0.31{\pm}0.14$ & $1.29{\pm}0.44$ & $1.91{\pm}1.37$ & $2.38{\pm}1.23$ & $\mathbf{3.63{\pm}1.64}$ & $1.19{\pm}1.91$ & $2.20{\pm}1.84$ \\
        DiffusionIMU & $0.59{\pm}0.29$ & $1.98{\pm}0.12$ & $1.99{\pm}0.95$ & $2.93{\pm}1.24$ & $4.34{\pm}1.96$ & $1.51{\pm}1.95$ & $2.65{\pm}1.99$ \\
        \textbf{IB (Ours)} & $\mathbf{0.30{\pm}0.03}$ & $\mathbf{1.12{\pm}0.37}$ & $\mathbf{1.49{\pm}0.62}$ & $2.33{\pm}1.29$ & $3.81{\pm}1.86$ & $1.08{\pm}2.02$ & $2.14{\pm}1.95$ \\
        \midrule
        \multicolumn{8}{@{}l}{\textit{Position TLR $\to 1$}} \\
        \midrule
        IONet & $\mathbf{0.97{\pm}0.03}$ & $1.04{\pm}0.03$ & $\mathbf{0.98{\pm}0.03}$ & $\mathbf{0.97{\pm}0.03}$ & $0.90{\pm}0.07$ & $0.93{\pm}0.09$ & $0.94{\pm}0.07$ \\
        RoNINResNet & $0.94{\pm}0.03$ & $\mathbf{1.00{\pm}0.03}$ & $\mathbf{0.98{\pm}0.02}$ & $0.96{\pm}0.02$ & $0.90{\pm}0.06$ & $0.90{\pm}0.09$ & $0.93{\pm}0.07$ \\
        RoNINLSTM & $1.06{\pm}0.11$ & $1.02{\pm}0.03$ & $1.24{\pm}0.10$ & $1.35{\pm}0.19$ & $1.36{\pm}0.23$ & $1.46{\pm}0.24$ & $1.35{\pm}0.23$ \\
        RoNINTCN & $1.13{\pm}0.11$ & $1.02{\pm}0.02$ & $1.22{\pm}0.11$ & $1.31{\pm}0.17$ & $1.28{\pm}0.17$ & $1.34{\pm}0.16$ & $1.29{\pm}0.17$ \\
        TLIO & $0.94{\pm}0.03$ & $1.01{\pm}0.03$ & $\mathbf{0.98{\pm}0.03}$ & $0.96{\pm}0.03$ & $0.89{\pm}0.08$ & $0.90{\pm}0.09$ & $0.93{\pm}0.07$ \\
        EqNIO (O(2)) & $0.96{\pm}0.02$ & $\mathbf{1.00{\pm}0.01}$ & $\mathbf{0.98{\pm}0.03}$ & $\mathbf{0.97{\pm}0.03}$ & $0.91{\pm}0.06$ & $0.88{\pm}0.10$ & $0.93{\pm}0.08$ \\
        DiffusionIMU & $0.88{\pm}0.03$ & $0.93{\pm}0.02$ & $0.91{\pm}0.02$ & $0.91{\pm}0.03$ & $0.85{\pm}0.06$ & $0.87{\pm}0.07$ & $0.88{\pm}0.06$ \\
        \textbf{IB (Ours)} & $0.96{\pm}0.02$ & $1.02{\pm}0.03$ & $\mathbf{0.98{\pm}0.03}$ & $\mathbf{0.97{\pm}0.03}$ & $\mathbf{0.92{\pm}0.07}$ & $\mathbf{0.95{\pm}0.07}$ & $\mathbf{0.95{\pm}0.06}$ \\
        \midrule
        \multicolumn{8}{@{}l}{\textit{Position MCS $\uparrow$}} \\
        \midrule
        IONet & -- & -- & -- & -- & -- & -- & -- \\
        RoNINResNet & -- & -- & -- & -- & -- & -- & -- \\
        RoNINLSTM & $0.92{\pm}0.20$ & $0.85{\pm}0.32$ & $0.68{\pm}0.46$ & $0.53{\pm}0.58$ & $0.48{\pm}0.60$ & $0.42{\pm}0.59$ & $0.50{\pm}0.59$ \\
        RoNINTCN & $0.88{\pm}0.25$ & $0.82{\pm}0.35$ & $0.74{\pm}0.43$ & $0.57{\pm}0.56$ & $0.52{\pm}0.59$ & $0.43{\pm}0.59$ & $0.53{\pm}0.58$ \\
        TLIO & -- & -- & -- & -- & -- & -- & -- \\
        EqNIO (O(2)) & -- & -- & -- & -- & -- & -- & -- \\
        DiffusionIMU & $0.98{\pm}0.05$ & $\mathbf{0.88{\pm}0.29}$ & $0.93{\pm}0.21$ & $0.75{\pm}0.48$ & $0.71{\pm}0.50$ & $0.65{\pm}0.48$ & $0.73{\pm}0.48$ \\
        \textbf{IB (Ours)} & $\mathbf{0.99{\pm}0.05}$ & $\mathbf{0.88{\pm}0.29}$ & $\mathbf{0.96{\pm}0.18}$ & $\mathbf{0.79{\pm}0.44}$ & $\mathbf{0.76{\pm}0.45}$ & $\mathbf{0.86{\pm}0.31}$ & $\mathbf{0.81{\pm}0.41}$ \\
        \midrule
        \multicolumn{8}{@{}l}{\textit{Orientation ATE (rad) $\downarrow$}} \\
        \midrule
        IONet & $1.67{\pm}0.17$ & $1.91{\pm}0.04$ & $1.80{\pm}0.15$ & $2.10{\pm}0.11$ & $2.12{\pm}0.10$ & $1.86{\pm}0.37$ & $1.98{\pm}0.27$ \\
        \textbf{IB (Ours)} & $\mathbf{0.81{\pm}0.55}$ & $\mathbf{1.08{\pm}0.04}$ & $\mathbf{0.77{\pm}0.43}$ & $2.06{\pm}0.24$ & $2.06{\pm}0.15$ & $\mathbf{0.47{\pm}0.40}$ & $\mathbf{1.35{\pm}0.81}$ \\
        \midrule
        \multicolumn{8}{@{}l}{\textit{Orientation RTE (rad) $\downarrow$}} \\
        \midrule
        IONet & $1.97{\pm}0.66$ & $\mathbf{1.37{\pm}0.18}$ & $1.85{\pm}0.56$ & $2.11{\pm}0.34$ & $2.10{\pm}0.29$ & $1.77{\pm}0.43$ & $1.95{\pm}0.44$ \\
        \textbf{IB (Ours)} & $\mathbf{0.62{\pm}0.55}$ & $1.45{\pm}0.58$ & $\mathbf{0.81{\pm}0.92}$ & $\mathbf{1.92{\pm}0.29}$ & $\mathbf{2.03{\pm}0.32}$ & $\mathbf{0.38{\pm}0.64}$ & $\mathbf{1.29{\pm}0.92}$ \\
        \midrule
        \multicolumn{8}{@{}l}{\textit{Orientation TLR $\to 1$}} \\
        \midrule
        IONet & $2.55{\pm}0.24$ & $4.05{\pm}1.59$ & $5.59{\pm}2.17$ & $2.33{\pm}0.89$ & $2.27{\pm}0.86$ & $1.36{\pm}0.94$ & $2.54{\pm}1.79$ \\
        \textbf{IB (Ours)} & $\mathbf{0.88{\pm}0.13}$ & $\mathbf{0.34{\pm}0.07}$ & $\mathbf{0.98{\pm}0.38}$ & $\mathbf{0.39{\pm}0.20}$ & $\mathbf{0.35{\pm}0.10}$ & $\mathbf{0.99{\pm}0.09}$ & $\mathbf{0.65{\pm}0.36}$ \\
        \midrule
        \multicolumn{8}{@{}l}{\textit{Orientation MCS $\uparrow$}} \\
        \midrule
        IONet & -- & -- & -- & -- & -- & -- & -- \\
        \textbf{IB (Ours)} & $\mathbf{0.83{\pm}0.30}$ & $\mathbf{0.33{\pm}0.57}$ & $\mathbf{0.94{\pm}0.19}$ & $\mathbf{0.13{\pm}0.58}$ & $\mathbf{0.08{\pm}0.59}$ & $\mathbf{0.99{\pm}0.07}$ & $\mathbf{0.35{\pm}0.64}$ \\
        \bottomrule
    }
\end{table*}
\autoref{tab:position_metrics} reports results on the hybrid setting across six test splits. IB's lowest positional ATE ($0.42 \pm 0.10$\,m) and RTE ($0.30 \pm 0.03$\,m) occur on OxIOD (V), while RoNIN-U has its highest positional ATE ($5.14 \pm 3.33$\,m). The larger variance may reflect the split's device and annotation heterogeneity.

In aggregate, EqNIO has the lowest positional ATE ($2.63 \pm 1.97$\,m) and RoNINResNet the lowest RTE ($2.11 \pm 1.83$\,m); IB follows with ATE $2.84 \pm 2.54$\,m and RTE $2.14 \pm 1.95$\,m, third and second, respectively, so no single method dominates position under this pooled protocol. For orientation, IB has lower ATE than IONet on every split ($1.35$ vs.\ $1.98$ in aggregate). Both orientation-output methods degrade on RoNIN; IB's orientation ATE is $2.06$\,rad on both RoNIN splits versus $0.47$\,rad on TLIO. The RoNIN authors report switching to reference orientations during training when estimated device orientations have end-sequence alignment error above $20^\circ$~\citep{herath2020ronin}, highlighting the sensitivity of this benchmark to orientation alignment.

IONet's orientation TLR is far from one on every split, reaching $5.59 \pm 2.17$ on RIDI, which indicates a scale mismatch of its integrated orientation under this evaluation rather than an architectural effect.

\subsubsection{Probabilistic View and Proofs for Section~\ref{sec:method_justification}}
\label{app:bridge_proofs}
Throughout, $(X_0,X_1)\sim q$, $X_t=(1-t)X_0+tX_1$, and $U=X_1-X_0$ denotes the bridge displacement. We assume that $\Psi(y,y')\ge\Psi(y',y')$ for all $y,y'$, that the uncertainty weights in $\Psi$ are fixed, and that the minimizer in \autoref{eq:bayes} exists, is unique, and admits a measurable selection. Propositions~\ref{prop:drift}--\ref{prop:consistency} are stated for any minimizer of the corresponding conditional risk; uniqueness is invoked only in the pointwise identification of the boundary minimizer, and where the loss admits ties (e.g., $\ell_1$ medians or scale-invariant cosine terms) the statements hold for every minimizer without change.

\paragraph{Markov and augmented drifts.}
For squared error, the minimizer of $\mathbb{E}\|v(c)-U\|^2$ over measurable $v$ is the conditional mean $\mathbb{E}[U\mid c]$ (\autoref{eq:decomp}). With the Markov input $c=(X_t,t)$ this is $v^{\mathrm{M}}(x,t)=\mathbb{E}[U\mid X_t=x]$. Its ODE reproduces the marginal laws of $X_t$~\citep{lipman2023flow}, but its endpoint map need not reproduce the training coupling: where straight paths cross, the flow rewires the pairs~\citep{liu2023rectified}. With the augmented input $c=(X_t,t,X_0)$ the minimizer is $v^{\mathrm{A}}(x,t,x_0)=\mathbb{E}[U\mid X_t=x,X_0=x_0]$. For $t\in(0,1]$ the conditional law of $X_1$ given $(X_t,X_0)=(x,x_0)$ is the Dirac mass at $x_0+(x-x_0)/t$, so $v^{\mathrm{A}}=(x-x_0)/t$; for $t=0$ it is $q(x_1\mid x_0)$. The noise-free augmented bridge therefore returns a point estimate from $q(x_1\mid x_0)$ rather than a sample from it. Propositions~\ref{prop:drift}--\ref{prop:consistency} make this precise for a general $\Psi$.

\paragraph{Proof of Proposition~\ref{prop:drift}.}
Write $c=(x_t,t,x_0)$ and $\hat{y}(c)=x_t+(1-t)\,v(c)$. Because $v$ is an arbitrary measurable function of $c$, \autoref{eq:cbm_loss} equals $\mathbb{E}_c\big[\mathbb{E}[\Psi(\hat{y}(c),X_1)\mid c]\big]$ and is minimized by minimizing the inner conditional risk separately for each $c$. For $t\in(0,1)$, $X_1=x_0+(x_t-x_0)/t$ is determined by $c$, and $v^\star=(x_t-x_0)/t$ gives $\hat{y}=\big(x_t-(1-t)x_0\big)/t=X_1$, which attains the smallest value $\Psi(X_1,X_1)$. For $t=1$, $\hat{y}=x_t=X_1$ for every $v$, so $v^\star$ is again a minimizer. For $t=0$, $c=(x_0,0,x_0)$, $\hat{y}=x_0+v$, and the conditional law of $X_1$ is $q(x_1\mid x_0)$; by \autoref{eq:bayes} the inner risk $\mathbb{E}[\Psi(x_0+v,X_1)\mid x_0]$ is minimized by $v=m_\Psi(x_0)-x_0$. \hfill$\square$

\paragraph{Proof of Proposition~\ref{prop:onestep}.}
Fix $x_0$ and, for $w\in\mathbb{R}^{6\times N}$, let $\ell_w(t)=x_0+t\,w$. For $t\in(0,1]$, $v^\star(\ell_w(t),t,x_0)=(\ell_w(t)-x_0)/t=w=\dot{\ell}_w(t)$, so every $\ell_w$ is an integral curve on $(0,1]$: the field is singular at $t=0$, and the interior dynamics alone do not determine $w$. At the boundary, $v^\star(x_0,0,x_0)=m_\Psi(x_0)-x_0=:w^\star$. Consider an explicit Runge--Kutta method with coefficients $(a_{ij},b_i,c_i)$ satisfying the consistency conditions $\sum_i b_i=1$ and $c_i=\sum_{j<i}a_{ij}$, which hold for Euler, Heun, and RK4. Suppose the current iterate satisfies $x_n=\ell_{w^\star}(t_n)$. If the stages $k_1,\dots,k_{i-1}$ all equal $w^\star$, stage $i$ is evaluated at the state $x_n+h\sum_{j<i}a_{ij}k_j=\ell_{w^\star}(t_n+c_ih)$ and time $t_n+c_ih$, hence $k_i=w^\star$, by the interior formula if $t_n+c_ih>0$ and by the boundary value otherwise. By induction all stages equal $w^\star$, and $x_{n+1}=x_n+h\sum_i b_ik_i=\ell_{w^\star}(t_n+h)$. Starting from $x_0=\ell_{w^\star}(0)$, every step sequence that ends at $t=1$ therefore returns $\ell_{w^\star}(1)=m_\Psi(x_0)$. \hfill$\square$

\paragraph{Proof of Proposition~\ref{prop:consistency}.}
Call a function class $\mathcal{F}$ sufficiently rich if it contains $v^\star$ and is closed under gluing along $t=0$: for $v_1,v_2\in\mathcal{F}$, the function equal to $v_1$ on $\{t=0\}$ and to $v_2$ on $\{t>0\}$ belongs to $\mathcal{F}$; the class of all measurable drifts is an example. Under $\pi_\rho$, $\mathcal{L}_{\mathrm{bnd}}$ depends only on the restriction of $v$ to $\{t=0\}$ and $\mathcal{L}_{\mathrm{int}}$ only on its restriction to $\{t>0\}$, because the uniform component assigns zero mass to $t=0$. Let $\hat{v}\in\mathcal{F}$ minimize $\mathcal{L}_{\text{CBM}}=\rho\,\mathcal{L}_{\mathrm{bnd}}+(1-\rho)\,\mathcal{L}_{\mathrm{int}}$ with $\rho\in(0,1]$, and let $\tilde{v}\in\mathcal{F}$ glue $v^\star$ on $\{t=0\}$ to $\hat{v}$ on $\{t>0\}$. Then $\mathcal{L}_{\mathrm{int}}(\tilde{v})=\mathcal{L}_{\mathrm{int}}(\hat{v})$ and, by Proposition~\ref{prop:drift}, $\mathcal{L}_{\mathrm{bnd}}(\tilde{v})\le\mathcal{L}_{\mathrm{bnd}}(\hat{v})$. Optimality of $\hat{v}$ and $\rho>0$ force $\mathcal{L}_{\mathrm{bnd}}(\hat{v})=\mathcal{L}_{\mathrm{bnd}}(v^\star)$, so $x_0+\hat{v}(x_0,0,x_0)$ minimizes the conditional risk in \autoref{eq:bayes} for $q$-almost every $x_0$ and, by uniqueness, equals $m_\Psi(x_0)$. For $\rho=0$ the boundary restriction does not enter the objective and is left undetermined. \hfill$\square$

\paragraph{Stochastic extension.}
With a Brownian bridge $X_t=(1-t)X_0+tX_1+\sigma\sqrt{t(1-t)}\,\varepsilon$, $\varepsilon\sim\mathcal{N}(0,I)$, the target is no longer determined by $(X_t,X_0)$ for $t\in(0,1)$, and a bridge model that takes the source endpoint as input samples from $q(x_1\mid x_0)$~\citep{zhou2024ddbm}. This variant would provide predictive samples and uncertainty at the cost of multi-step inference; the limit $\sigma\to0$ recovers the estimator studied here. We leave it to future work.

\paragraph{Scope.}
The statements above concern population minimizers for fixed uncertainty weights. They do not imply that a finite network learns the interior field accurately, that $\mathcal{L}_{\mathrm{int}}$ improves the deployed predictor at finite capacity, or that $m_\Psi$ integrates into low-drift trajectories; the $\rho$ sweep tests sensitivity to boundary supervision but does not isolate the benefit of interior samples.

\subsubsection{Boundary-Biased Timestep Sampling Analysis by Datasets}
\label{app:boundary_ablation}
Training draws $t\sim\pi_\rho$ (\autoref{eq:cbm_loss}): each window receives $t\sim\mathcal{U}[0,1]$, which is set to $0$ with probability $\rho$. Splitting the objective by mixture component gives
\begin{multline*}
  \mathcal{L}_{\text{CBM}}
  =\rho\,\underbrace{\mathbb{E}_{q}\,\Psi\big(x_0+v_\theta(x_0,0,x_0,z_c),\,x_1\big)}_{\mathcal{L}_{\mathrm{bnd}}}\\
  +(1-\rho)\,\underbrace{\mathbb{E}_{t\sim\mathcal{U}(0,1]}\,\mathbb{E}_{q}\,\Psi\big(x_t+(1-t)\,v_\theta(x_t,t,x_0,z_c),\,x_1\big)}_{\mathcal{L}_{\mathrm{int}}}.
\end{multline*}
$\mathcal{L}_{\mathrm{bnd}}$ is exactly the deployed one-step task (\autoref{eq:inference}), and $\mathcal{L}_{\mathrm{int}}$ is the interior reconstruction task. By Proposition~\ref{prop:consistency}, positive boundary mass yields the same population predictor $m_\Psi$ at $t=0$; $\rho$ therefore does not change what the model should predict, only how training signal is divided between the deployed input and the interior. At $\rho=0$ the deployed value is learned only by extrapolation $t\to0$.

The same analysis explains the solver results in \autoref{subsec:Solver}. By Proposition~\ref{prop:onestep}, all consistent explicit Runge--Kutta schemes return $m_\Psi(x_0)$ under $v^\star$, so additional steps or higher order cannot improve on one Euler step at the optimum. One Euler step queries the network only at $t=0$, whereas multi-step and higher-order solvers also query it at $t>0$, where the learned field receives mass $(1-\rho)$ and has its own approximation error. Differences between solvers therefore measure the interior approximation error, not discretization error; whether this error grows with $\rho$ at finite capacity is an empirical question that the solver curves and the $\rho$ sweep should answer together.

A sweep in which only $\rho$ changes, with source stacking in every row, is reported in \autoref{subsec:attribution_protocol}.

One-step distillation frameworks such as Inverse Bridge Matching Distillation (IBMD)~\citep{gushchininverse} offer an alternative route to single-step inference. Concatenating $x_0$ does not leak the target at deployment: at $t=0$ the network receives only $(x_0,0,x_0,z_c)$, and the partial reveal $x_t-x_0=t\,(x_1-x_0)$ is present only for $t>0$ during training. The relevant risk is instead that the network relies on this reveal and transfers poorly to $t=0$; the boundary atom $\rho\,\delta_0$ supervises the deployed input directly.

\subsubsection{Component Map}
\label{app:components}
\autoref{tab:components} lists each design choice with the problem it addresses and the evidence reported in the main text.

\begin{table}[t]
  \centering
  \caption{\revised{Component map. Each design choice, the problem it addresses, and the evidence reported in \autoref{sec:evaluation}.}}
  \label{tab:components}
  \scriptsize
  \begin{tabular}{@{}l p{0.26\linewidth} p{0.44\linewidth}@{}}
    \toprule
    \textbf{Component} & \textbf{Problem addressed} & \textbf{Evidence} \\
    \midrule
    Source stacking & Paired paths cross, so a state-only drift must average incompatible displacements & Interior target becomes $(x_t-x_0)/t$ and the irreducible term of \autoref{eq:decomp} vanishes (Prop.~\ref{prop:drift}) \\
    Boundary atom $\rho\,\delta_0$ & Inference queries only $t=0$, which $\mathcal{U}[0,1]$ never draws & $\rho=0$ gives $1.9$--$2.6\times$ the ATE of $\rho>0$ with stacking in every row (\autoref{tab:matched_attribution}) \\
    Interior samples & Graded version of the deployed task: the reveal $x_t-x_0=t\,(x_1-x_0)$ vanishes as $t\to0$ & Unbiased at the optimum (Prop.~\ref{prop:consistency}); no ATE gain at convergence, small per-sample gain on unseen subjects (\autoref{tab:converged}, \autoref{tab:per_sample}) \\
    Mamba3 backbone & Inertial integration is a first-order linear recurrence; attention costs $\mathcal{O}(N^2)$ & Trapezoidal rule in the recurrence; a transformer raises ATE to $6.75/7.61$\,m (\autoref{tab:ablation}) \\
    VAE latent $z_c$ & A window-level summary of the source & Zero token raises seen-subject ATE to $3.80$\,m; unseen within seed variation (\autoref{tab:ablation}) \\
    Structured loss & Integration accumulates window sums, which pointwise error does not score & MSE raises ATE to $5.18/6.77$\,m (\autoref{tab:ablation}) \\
    \bottomrule
  \end{tabular}
\end{table}

\subsubsection{Boundary-Rate Sweep}
\label{subsec:attribution_protocol}
\begin{table*}[t]
    \centering
    \caption{One-factor ablations on RoNIN seen (S) and unseen (U) subjects (mean $\pm$ std over test sequences; same early-stopping rule). Checkmarks: VAE latent $z_c$, source stacking (Stack), boundary atom (Bnd.). Cost as in \autoref{tab:baseline_position_error}; DDIM latency includes steps. Bold marks the lowest position error; orientation ($1.81$--$2.17$\,rad, near chance) is unmarked. All rows use seed $997$.}
    \label{tab:ablation}
    \scriptsize
    \compacttabular{13}{l ccc cccc cc ccc}{%
        \toprule
        \multirow{2}{*}{\textbf{Variant}} & \multirow{2}{*}{\textbf{VAE}} & \multirow{2}{*}{\textbf{Stack}} & \multirow{2}{*}{\textbf{Bnd.}} & \multicolumn{2}{c}{\textbf{Pos.\ ATE (m)}} & \multicolumn{2}{c}{\textbf{Pos.\ RTE (m)}} & \multicolumn{2}{c}{\textbf{Ori.\ ATE (rad)}} & \textbf{Params} & \textbf{FLOPs} & \textbf{Lat.} \\
        \cmidrule(lr){5-6} \cmidrule(lr){7-8} \cmidrule(lr){9-10}
        & & & & S & U & S & U & S & U & (M) & (G) & (ms) \\
        \midrule
        \textbf{IB (Ours, $\rho=0.5$)} & \checkmark & \checkmark & \checkmark & $3.39{\pm}1.53$ & $\mathbf{4.55{\pm}2.43}$ & $2.36{\pm}1.22$ & $3.80{\pm}2.02$ & $2.03{\pm}0.21$ & $2.16{\pm}0.13$ & 1.95 & 0.87 & 5.92 \\
        \midrule
        \multicolumn{13}{@{}l}{\textit{Components}} \\
        \quad MSE loss             & \checkmark & \checkmark & \checkmark & $5.18{\pm}2.07$ & $6.77{\pm}3.71$ & $2.94{\pm}1.28$ & $4.46{\pm}2.14$ & $2.04{\pm}0.21$ & $2.14{\pm}0.15$ & 1.95 & 0.87 & 5.93 \\
        \quad Transformer backbone & \checkmark & \checkmark & \checkmark & $6.75{\pm}3.64$ & $7.61{\pm}4.12$ & $4.84{\pm}2.86$ & $6.47{\pm}3.19$ & $2.03{\pm}0.23$ & $2.03{\pm}0.19$ & 2.10 & 0.96 & 3.36 \\
        \quad Zero token for $z_c$ & --         & \checkmark & \checkmark & $3.80{\pm}1.76$ & $5.01{\pm}2.82$ & $2.44{\pm}1.25$ & $3.79{\pm}2.04$ & $1.99{\pm}0.21$ & $2.09{\pm}0.19$ & 1.84 & 0.86 & 5.77 \\
        \midrule
        \multicolumn{13}{@{}l}{\textit{Boundary rate}} \\
        \quad $\rho=0$ (uniform)    & \checkmark & --         & --         & $4.10{\pm}1.93$ & $5.33{\pm}3.03$ & $2.45{\pm}1.33$ & $3.86{\pm}1.99$ & $1.99{\pm}0.25$ & $2.10{\pm}0.17$ & 1.95 & 0.86 & 5.87 \\
        \quad Direct regression     & \checkmark & --         & --         & $3.42{\pm}1.60$ & $5.53{\pm}3.77$ & $2.33{\pm}1.28$ & $3.85{\pm}1.88$ & $2.07{\pm}0.17$ & $2.06{\pm}0.17$ & 1.92 & 0.84 & 5.85 \\
        \midrule
        \multicolumn{13}{@{}l}{\textit{Learning paradigm}} \\
        \quad Flow matching  & \checkmark & \checkmark & \checkmark & $\mathbf{3.20{\pm}1.46}$ & $5.33{\pm}4.44$ & $\mathbf{2.24{\pm}1.27}$ & $\mathbf{3.71{\pm}1.84}$ & $2.04{\pm}0.19$ & $2.13{\pm}0.17$ & 1.95 & 0.87 & 5.92 \\
        \quad DDIM, 10 steps & \checkmark & \checkmark & --         & $4.30{\pm}1.92$ & $5.57{\pm}2.51$ & $2.52{\pm}1.24$ & $\mathbf{3.71{\pm}1.64}$ & $2.05{\pm}0.21$ & $2.10{\pm}0.14$ & 1.95 & 8.65 & 58.9 \\
        \quad DDIM, 40 steps & \checkmark & \checkmark & --         & $5.23{\pm}2.10$ & $6.13{\pm}2.59$ & $2.61{\pm}1.24$ & $3.74{\pm}1.64$ & $2.09{\pm}0.15$ & $2.13{\pm}0.09$ & 1.95 & 34.6 & 235.6 \\
        \bottomrule
    }
\end{table*}

The learning-paradigm variants in \autoref{tab:learning_paradim_2} differ in more than one component. To isolate the timestep distribution, the runs in \autoref{tab:matched_attribution} share the dataset manifests, initialization and seed, frozen VAE, Mamba3 backbone, source stacking, structured loss, optimizer, batch size $128$, and checkpoint-selection rule, and differ only in $\pi_\rho$ of \autoref{eq:cbm_loss}. Each run is trained for 10 epochs, so all errors are higher than those of the converged models in \autoref{tab:ablation}.

\begin{table}[htbp]
    \centering
    \caption{Boundary-rate sweep on RoNIN with source stacking in every row (mean $\pm$ standard deviation over seeds $997/42/123$, 10 epochs, one Euler step from $t=0$). Val.\ is the validation planar position error used to select the checkpoint; ATE and RTE are in meters, averaged over the three seeds. The last row is the boundary-matched control: $\rho=1$ at batch size $64$ for the same $18{,}820$ optimizer steps, i.e.\ as many $t=0$ samples per step as $\rho=0.5$ at batch size $128$, but no interior samples. Bold marks the lowest value per column.}
    \label{tab:matched_attribution}
    \scriptsize
    \compacttabular{6}{l c cc cc}{%
        \toprule
        \multirow{2}{*}{\textbf{$\rho$}} & \multirow{2}{*}{\textbf{Val.}} & \multicolumn{2}{c}{\textbf{ATE (m) $\downarrow$}} & \multicolumn{2}{c}{\textbf{RTE (m) $\downarrow$}} \\
        \cmidrule(lr){3-4} \cmidrule(l){5-6}
        & & Seen & Unseen & Seen & Unseen \\
        \midrule
        $0$ (uniform)    & $0.295$ & $15.36 \pm 5.52$ & $16.76 \pm 6.98$ & $5.60 \pm 0.48$ & $6.89 \pm 0.51$ \\
        $0.2$            & $0.216$ & $5.80 \pm 0.18$  & $8.33 \pm 0.95$  & $3.23 \pm 0.02$ & $4.72 \pm 0.15$ \\
        $0.3$            & $0.208$ & $5.97 \pm 0.54$  & $8.61 \pm 1.12$  & $3.11 \pm 0.10$ & $4.61 \pm 0.17$ \\
        $0.5$            & $0.198$ & $6.03 \pm 0.20$  & $\mathbf{7.60 \pm 0.92}$ & $2.97 \pm 0.02$ & $4.35 \pm 0.05$ \\
        $1$ (regression) & $\mathbf{0.192}$ & $6.23 \pm 0.79$ & $7.81 \pm 0.78$ & $\mathbf{2.89 \pm 0.05}$ & $\mathbf{4.33 \pm 0.05}$ \\
        \midrule
        $1$, batch $64$  & $0.199$ & $5.95 \pm 0.52$ & $8.37 \pm 1.14$ & $3.02 \pm 0.05$ & $4.47 \pm 0.17$ \\
        \bottomrule
    }
\end{table}
With source stacking active in all runs, uniform scheduling ($\rho=0$) yields $1.9$--$2.6$ times the ATE of every positive-boundary-mass schedule ($15.36$ vs.\ $5.80$--$6.23$\,m seen; $16.76$ vs.\ $7.60$--$8.61$\,m unseen), and the seed spread of $\rho=0$ is an order of magnitude larger. This contrast supports direct supervision of the deployed boundary query in the matched training regime. Relative to the direct-regression control ($\rho=1$), no mixed schedule is better beyond seed variation, and $\rho=1$ gives the lowest RTE ($2.89/4.33$\,m) and validation error ($0.192$), so the effects of interior training are metric-dependent in this ten-epoch comparison. The boundary-matched control ($\rho=1$, batch $64$) does not differ significantly from $\rho=0.5$ ($6.03$ vs.\ $5.95$\,m seen, $p_{\mathrm{W}}=0.78$; $7.60$ vs.\ $8.37$\,m unseen, $p_{\mathrm{W}}=0.12$), so the sweep does not separate interior training from the number of $t=0$ samples. \autoref{tab:converged} repeats the comparison of $\rho=0.5$ and $\rho=1$ at convergence over three seeds and finds no significant ATE difference ($p_{\mathrm{W}}=0.64$ and $0.83$). The converged $\rho=0$ row of \autoref{tab:ablation} ($4.10/5.33$\,m, seed $997$, without source stacking) does not collapse; the sweep’s uniform-scheduling failure is consistent with a convergence-rate effect under stacking, and the cell $\rho=0$ $\times$ stacking $\times$ converged was not run, so the attribution remains a hypothesis.

\begin{table}[t]
  \centering
  \caption{\revised{Converged matched control on RoNIN (ATE and RTE in meters; mean $\pm$ std over seeds $997/42/123$; EqNIO is a single run). All rows use the same RoNIN protocol; $\rho=1$ uses the identical training setup and differs only in the time scheduler. Paired Wilcoxon on the seed-averaged per-sequence ATE: $\rho=0.5$ vs.\ $\rho=1$, $p_{\mathrm{W}}=0.64$ (seen) and $0.83$ (unseen); IB vs.\ EqNIO, $0.36$ and $0.20$.}}
  \label{tab:converged}
  \scriptsize
  \compacttabular{5}{l cc cc}{%
    \toprule
    \multirow{2}{*}{\textbf{Model}} & \multicolumn{2}{c}{\textbf{ATE (m) $\downarrow$}} & \multicolumn{2}{c}{\textbf{RTE (m) $\downarrow$}} \\
    \cmidrule(lr){2-3} \cmidrule(l){4-5}
    & Seen & Unseen & Seen & Unseen \\
    \midrule
    EqNIO                    & $3.54$          & $\mathbf{4.64}$ & $2.72$          & $3.97$ \\
    \textbf{IB ($\rho=0.5$)} & $\mathbf{3.37{\pm}0.03}$ & $4.96{\pm}0.36$ & $\mathbf{2.34{\pm}0.04}$ & $3.76{\pm}0.04$ \\
    $\rho=1$ (regression)    & $3.41{\pm}0.24$ & $4.97{\pm}0.15$ & $2.37{\pm}0.04$ & $\mathbf{3.75{\pm}0.04}$ \\
    \bottomrule
  }
\end{table}

\begin{table}[t]
  \centering
  \caption{\revised{Per-sample accuracy on RoNIN seen (S) and unseen (U) subjects, in meters per second, radians per second and meters; mean over the three seeds for IB and $\rho=1$, single run otherwise. Velocity and angular-rate RMSE are taken over samples and axes; the displacement error compares the within-window displacement with both trajectories anchored at the window start. The last column is the within-window part of the velocity error, i.e.\ the part that a window-level output cannot represent. Window-level outputs (EqNIO) are spread uniformly over their window; the oracle spreads the exact window displacement, so no output constant within each window has a lower velocity RMSE. Bold marks the best non-oracle value per column.}}
  \label{tab:per_sample}
  \scriptsize
  \compacttabular{9}{l cc cc cc cc}{%
    \toprule
    \multirow{2}{*}{\textbf{Model}} & \multicolumn{2}{c}{\textbf{Vel.\ RMSE}} & \multicolumn{2}{c}{\textbf{Ang.-rate RMSE}} & \multicolumn{2}{c}{\textbf{Disp.\ error}} & \multicolumn{2}{c}{\textbf{Within-window vel.}} \\
    \cmidrule(lr){2-3} \cmidrule(lr){4-5} \cmidrule(lr){6-7} \cmidrule(l){8-9}
    & S & U & S & U & S & U & S & U \\
    \midrule
    EqNIO (spread)  & $0.182$ & $0.221$ & -- & -- & $0.080$ & $0.107$ & $0.120$ & $0.122$ \\
    DiffusionIMU    & $0.170$ & $0.220$ & -- & -- & $0.078$ & $0.111$ & $0.105$ & $0.109$ \\
    $\rho=1$ (regression) & $0.146$ & $0.206$ & $0.936$ & $1.044$ & $0.071$ & $0.101$ & $0.081$ & $0.107$ \\
    \textbf{IB ($\rho=0.5$)} & $\mathbf{0.145}$ & $\mathbf{0.202}$ & $\mathbf{0.926}$ & $\mathbf{1.034}$ & $\mathbf{0.070}$ & $\mathbf{0.100}$ & $\mathbf{0.079}$ & $\mathbf{0.101}$ \\
    \midrule
    Oracle          & $0.120$ & $0.122$ & $0.854$ & $0.937$ & $0.021$ & $0.021$ & $0.120$ & $0.122$ \\
    \bottomrule
  }
\end{table}

\subsubsection{Within-Window Resolution, Stationary Control, and Angular-Rate Floors}
\label{app:within_window_controls}
The following measurements are computed from the released seed-997 checkpoint through the repository loader and one-step inference path (single seed; reported alongside the three-seed means of \autoref{tab:per_sample} and not merged with them). They bound what the dense output and the angular-rate channel can claim on RoNIN.
\begin{table}[ht]
  \centering
  \caption{Within-window resolution and controls on the RoNIN test splits, single released checkpoint. ``Spread'' is the uniform spreading of the same model's window displacement, i.e.\ the window-level view of the same prediction; ``zero-rate'' is the trivial $\vec\omega\equiv 0$ predictor. The SO(3) column is the geodesic angle between $\mathrm{Exp}(\sum_i \vec\omega_i\,\Delta t)$ and $\prod_i \mathrm{Exp}(\vec\omega_i\,\Delta t)$ per 100-sample window. ``Stat.\ pred.\ speed'' is the mean predicted speed on windows whose reference speed stays below $0.1$\,m/s (hallucination control).}
  \label{tab:within_window_controls}
  \footnotesize
  \begin{tabular*}{\linewidth}{@{\extracolsep{\fill}} l ccccccc @{}}
    \toprule
    Split & Vel.\ RMSE dense & Vel.\ RMSE spread & Per-axis ATE dense & Per-axis ATE spread & SO(3) med/p95 ($^\circ$) & Zero-rate $\vec\omega$ RMSE (rad/s) & Stat.\ frac / pred.\ speed \\
    \midrule
    Seen   & $0.147$ & $0.173$ & $0.062$ & $0.065$ & $0.89/4.74$ & $0.384$ & $0.20$ / $0.075$\,m/s \\
    Unseen & $0.207$ & $0.215$ & $0.089$ & $0.091$ & $0.91/5.78$ & $0.415$ & $0.22$ / $0.076$\,m/s \\
    \bottomrule
  \end{tabular*}
\end{table}
Three facts follow from \autoref{tab:within_window_controls} and are stated here rather than buried in the main text. First, the dense output does resolve within-window motion that the uniform-spread view of the same prediction cannot: velocity RMSE is lower for the dense view on both splits ($0.147$ vs.\ $0.173$; $0.207$ vs.\ $0.215$\,m/s), consistent with the decomposition in \autoref{tab:per_sample}. Second, IB does not hallucinate motion at rest: on the $20$--$22\%$ of test windows whose reference speed stays below $0.1$\,m/s the mean predicted speed is $0.075$--$0.076$\,m/s. Third, the window-sum angular-rate proxy is adequate at this window length (median SO(3) commutator error $0.9^\circ$), while the trivial zero-rate predictor beats IB's angular-rate head ($0.38$--$0.42$ vs.\ $0.93$--$1.03$\,rad/s), which is why the angular-rate channel is scoped out of the RoNIN claims rather than presented as a contribution.

\subsubsection{Extended Learning Paradigm Ablations}
\label{subsec:learning_paradigm}
\begin{table}[ht]
    \centering
    \caption{Direction and scale metrics on RoNIN seen (S) and unseen (U) subjects (mean over test sequences) for the ablation variants in \autoref{tab:ablation} and the $\rho=1$ boundary-regression variant. Ori.\ and Pos.\ denote orientation and position. Bold marks the best value per column (MCS $\uparrow$, TLR $\rightarrow 1$).}
    \label{tab:learning_paradim_2}
    \scriptsize
    \compacttabular{9}{l cccc cccc}{%
        \toprule
        \multirow{2}{*}{\textbf{Variant}} & \multicolumn{2}{c}{\textbf{Pos.\ MCS} $\uparrow$} & \multicolumn{2}{c}{\textbf{Pos.\ TLR} $\rightarrow 1$} & \multicolumn{2}{c}{\textbf{Ori.\ MCS} $\uparrow$} & \multicolumn{2}{c}{\textbf{Ori.\ TLR} $\rightarrow 1$} \\
        \cmidrule(lr){2-3} \cmidrule(lr){4-5} \cmidrule(lr){6-7} \cmidrule(lr){8-9}
        & S & U & S & U & S & U & S & U \\
        \midrule
        \textbf{IB (Ours, $\rho=0.5$)} & \textbf{0.79} & \textbf{0.76} & 0.97 & 0.91 & \textbf{0.13} & 0.07 & 0.36 & 0.35 \\
        Zero token for $z_c$  & \textbf{0.79} & \textbf{0.76} & 0.96 & 0.91 & 0.12 & 0.07 & 0.37 & 0.30 \\
        $\rho=1$ (regression) & \textbf{0.79} & \textbf{0.76} & 0.97 & 0.92 & 0.12 & \textbf{0.08} & 0.45 & 0.41 \\
        $\rho=0$ (uniform)    & \textbf{0.79} & 0.75 & 0.97 & 0.91 & 0.09 & 0.05 & 0.46 & 0.55 \\
        Direct regression     & \textbf{0.79} & \textbf{0.76} & 0.97 & 0.90 & \textbf{0.13} & \textbf{0.08} & 0.36 & 0.30 \\
        Flow matching         & \textbf{0.79} & \textbf{0.76} & 0.97 & 0.91 & 0.12 & 0.07 & 0.44 & 0.36 \\
        DDIM, 10 steps        & 0.78 & 0.74 & 0.97 & 0.93 & 0.10 & 0.07 & \textbf{1.01} & 0.96 \\
        DDIM, 40 steps        & 0.77 & 0.72 & \textbf{0.99} & \textbf{0.95} & 0.10 & 0.07 & 1.03 & \textbf{1.03} \\
        \bottomrule
    }
\end{table}

\autoref{tab:learning_paradim_2} presents a detailed ablation study of our learning paradigm, analyzing the impact of three core architectural components:
\begin{itemize}[noitemsep, topsep=0pt]
    \item \textbf{Variational Autoencoding (VAE):} Is intended to provide a compact source representation; domain-generalization effects are not isolated here.
    \item \textbf{Observation Stacking (Obs.):} Supplies source information to the drift network; its benefit is confounded with the learning objective in the current rows.
    \item \textbf{Boundary-Biased Timestep Sampling (Bnd.):} Emphasizes source-boundary fit but does not establish that shortcut learning is mitigated.
\end{itemize}

The reported comparison uses the VAE module by default for most variants; all paradigms share the optimizer configuration, learning rate, and batch size of 128.

Additionally, we made structural adaptations to specific baselines to align with their underlying formulations. For the IB variant without the VAE, $z_c$ is replaced by a constant zero token and the network is otherwise unchanged. For Direct Regression, we disabled observation stacking; for the IB variant with uniform timestep sampling ($\rho=0$), both observation stacking and boundary biasing were disabled. Because direct regression and uniform sampling also change observation stacking, these rows are descriptive; \autoref{subsec:attribution_protocol} isolates the bridge. For DDIM, we adopted $x_0$-parameterization over $\epsilon$-parameterization to improve training stability.

\subsubsection{Trajectories Where EqNIO Is the Strongest Baseline}
\label{subsec:eqnio_trajectories}
\begin{figure}[htbp]
    \centering
    \includegraphics[width=0.9\linewidth]{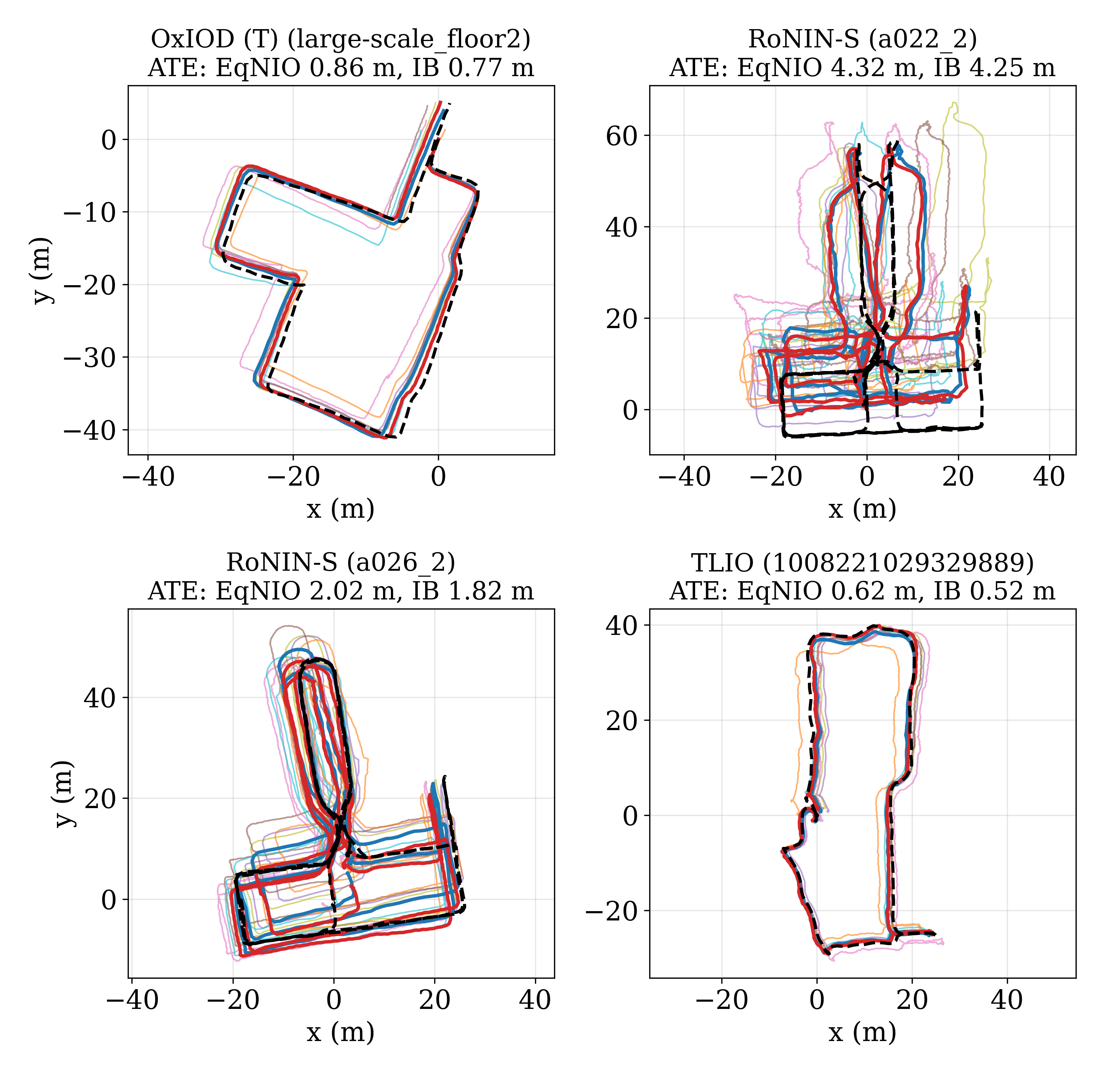}
    \includegraphics[width=0.9\linewidth]{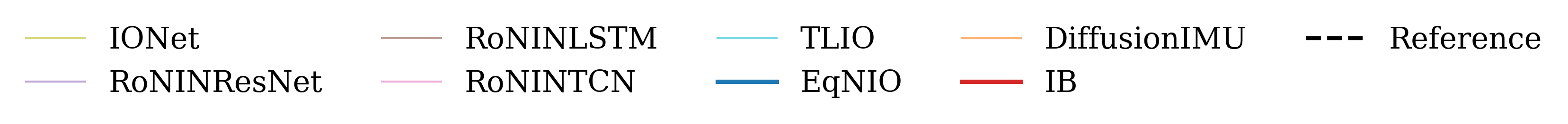}
    \caption{\textbf{Planar trajectories on test sequences where EqNIO is the most accurate baseline} under the pooled setting of \autoref{tab:position_metrics}. A sequence is shown if EqNIO has a lower position ATE than every other baseline and IB is at most $5\%$ above EqNIO; all four such sequences are shown, and on each of them IB has the lower ATE. Trajectories are integrated from a common origin without alignment; window-level methods change position once per 100-sample window.}
    \label{fig:eqnio_trajectories}
\end{figure}
\autoref{fig:eqnio_trajectories} compares IB with EqNIO on the sequences where EqNIO is the strongest baseline, selected by the rule stated in the caption rather than by the error of IB. On these sequences the dense estimate of IB follows the reference at the input resolution with an error no larger than that of EqNIO, which updates once per window. The examples are qualitative and do not replace the sequence-level statistics of \autoref{tab:position_metrics}.

\begin{figure}[htbp]
    \centering
    \includegraphics[width=\linewidth]{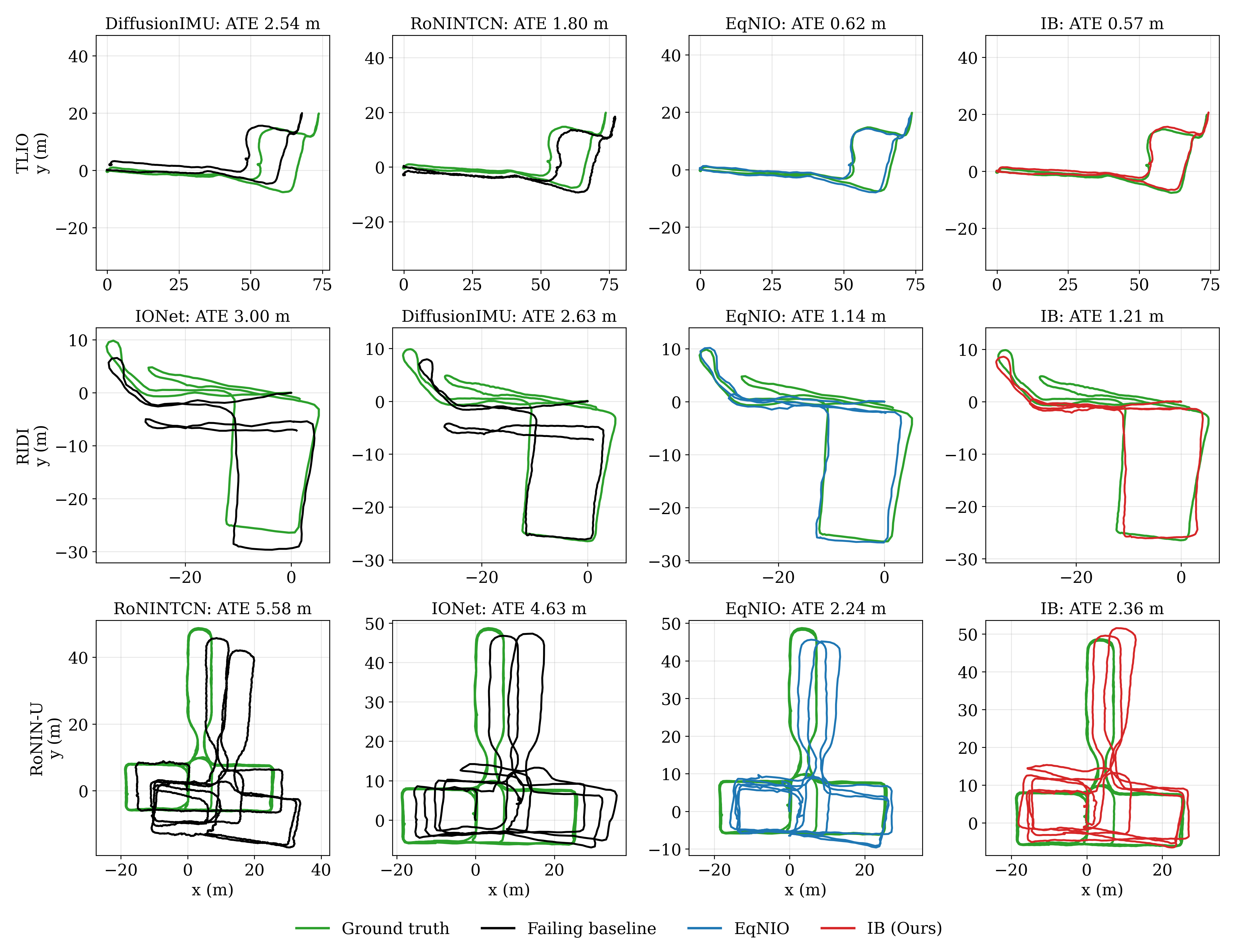}
    \caption{\textbf{Test sequences on which baselines fail and IB matches EqNIO} (pooled setting of \autoref{tab:position_metrics}). A sequence qualifies if some baseline has at least twice the position ATE of EqNIO and IB is within $10\%$ of EqNIO; nine sequences qualify, and the one with the largest failure ratio is shown for each of TLIO, RIDI, and RoNIN-U. Each row shows the two baselines with the highest ATE on that sequence, EqNIO, and IB against the ground truth, integrated from a common origin without alignment.}
    \label{fig:baseline_failures}
\end{figure}
On these sequences the failing baselines drift by $2.5$ to $4.1$ times the error of EqNIO, while IB stays within $10\%$ of EqNIO (\autoref{fig:baseline_failures}); on the TLIO sequence IB is also below EqNIO ($0.57$ vs.\ $0.62$\,m). IB reaches this accuracy with estimates at the input resolution, whereas EqNIO returns one displacement per window.


\end{document}